\documentclass{article} 
\usepackage{iclr2027_conference,times}

\usepackage{amsmath,amsfonts,bm}

\def\eqref#1{equation~\ref{#1}}

\def\1{\bm{1}}

\DeclareMathAlphabet{\mathsfit}{\encodingdefault}{\sfdefault}{m}{sl}
\SetMathAlphabet{\mathsfit}{bold}{\encodingdefault}{\sfdefault}{bx}{n}

\usepackage{hyperref}
\usepackage{url}
\usepackage{graphicx}
\usepackage{amsmath,amssymb,amsthm}
\usepackage{booktabs}
\usepackage[table]{xcolor}
\usepackage[most]{tcolorbox}
\usepackage{caption}
\usepackage{tabularx}

\newtcolorbox{highlightbox}{
    colback=gray!5,
    colframe=gray!50!black,
    boxrule=1pt,
    arc=4pt,
    left=8pt, right=8pt, top=6pt, bottom=6pt,
    fontupper=\normalsize,
    width=0.9\linewidth
}
\newtheorem{proposition}{Proposition}

\newtheorem{corollary}{Corollary}

\newcommand{\pth}{\pi_\theta}
\newcommand{\pref}{\pi_{\mathrm{ref}}}
\newcommand{\pf}{\pi_{\mathrm{f}}}
\newcommand{\Df}{\mathcal{D}_{\mathrm{f}}}
\newcommand{\KLdiv}{\mathrm{KL}}
\newcommand{\Dalpha}{D_{\alpha}}
\newcommand{\Eb}{\mathbb{E}}

\definecolor{lightblue}{RGB}{209, 232, 255}
\definecolor{leakred}{HTML}{FBE4E4}
\definecolor{leakredtext}{HTML}{9B2C2C}
\definecolor{forestgreen}{HTML}{E6F4EA}
\definecolor{forestgreentext}{HTML}{276B3E}
\definecolor{degenorange}{HTML}{FFF1E0}
\definecolor{degenorangetext}{HTML}{B7791F}
\definecolor{headergray}{HTML}{2D3748}
\definecolor{bordergray}{HTML}{CBD5E0}
\definecolor{gtblue}{HTML}{EAF1FB}

\title{Mode-Avoiding Unlearning via\\Negative-Order Rényi Divergence}

\author{Efstratios Zaradoukas, Yuxiao Li\\
Technical University of Munich\\
Munich Center for Machine Learning (MCML)\\
\texttt{\{efstratios.zaradoukas, yuxiao.li\}@tum.de} \\
\AND
Davide Gabrielli \\
Sapienza University of Rome \\
\texttt{gabrielli.d@di.uniroma1.it} \\
\And
Gjergji Kasneci \\
Technical University of Munich\\
Munich Center for Machine Learning (MCML)\\
\texttt{gjergji.kasneci@tum.de} \\
}

\iclrfinalcopy 
\begin{document}

\maketitle

\begin{abstract}
Recent work on continual learning in Large Language Models (LLMs) shows that on-policy finetuning is implicitly biased toward the solution of minimal KL divergence from the base model, allowing reverse-KL-driven objectives to learn new knowledge while largely preserving prior capabilities. We argue that unlearning can be viewed as the inverse analogue of continual learning: rather than adding a mode while preserving the rest of the distribution, it must remove a specific forget mode while leaving the rest of the distribution untouched. Existing unlearning methods, however, typically rely on off-policy objectives that push the model toward an idealized unlearning target, leading to utility collapse. Since KL divergence is itself the $\alpha \to 1$ limit of the R\'enyi divergence family and minimizing any positive-order Rényi divergence only attracts a model toward a target distribution, we introduce MARU (Mode-Avoiding R\'enyi Unlearning), a method that uses the negative-order R\'enyi divergence as a natural mode-avoiding objective for unlearning. Unlike most existing methods, which regularize against a retain set, MARU is defined on the forget set alone and requires no retain data. Extensive experiments on the TOFU benchmark show that MARU leads in forgetting on the hardest forget split (10\%) at 1B scale, while delivering substantially better resistance to membership inference attacks than comparable distillation-based methods, though these gains transfer less cleanly on MUSE. These results suggest that reframing unlearning through divergence geometry, rather than heuristic gradient objectives, offers a principled and effective path toward safe, controllable and utility-preserving unlearning in LLMs.
\end{abstract}

\section{Introduction}
\label{sec:intro}
Large Language Models (LLMs) owe much of their broad capabilities to training on massive, web-scale corpora. Yet this same scale makes it difficult to control what knowledge and skills the models have absorbed. Prior work has shown that LLMs can memorize and later reproduce personal information, copyrighted text, and other sensitive content present in their training data \citep{carlini2021extracting}. These risks have taken on new urgency as data protection regulations, including the GDPR's ``right to be forgotten'' \citep{regulation2016regulation}, the California Consumer Privacy Act (CCPA) \citep{pardau2018california}, and the EU AI Act \citep{eu2023aiact}, increasingly require that specific information be removed from deployed systems upon request. Since retraining an LLM from scratch to remove such content is computationally prohibitive, Machine Unlearning (MU) has emerged as a practical alternative, aiming to selectively erase targeted knowledge from a trained model while preserving its general capabilities.

Existing approaches to LLM unlearning are typically framed as a multi-objective problem, pairing a forget loss that suppresses targeted generations with an explicit retain regularizer that preserves utility on retain data \citep{liu2025rethinking, dorna2026openunlearning}. Within this landscape, gradient-based objectives such as Gradient Ascent (GA) and Gradient Difference (GD) directly penalize likelihood on the forget set; preference-style losses such as Negative Preference Optimization (NPO) and SimNPO reformulate forgetting as a preference-alignment problem that discourages specific outputs \citep{zhangnegative, fan2026simplicity}; and self-distillation-based objectives such as UNDIAL \citep{dong2025undial} and DUET \citep{zhong2026duet} transfer knowledge from a teacher model that guides the information-removal process. Despite this diversity, these methods share two limitations: the forget objective is typically chosen heuristically rather than derived from any account of why certain training dynamics preserve capability while others erode it, and utility is protected only by pairing the forget loss with an explicit retain regularizer, which adds retain data, hyperparameters, and compute.

\begin{figure}[t]
    \centering
    \includegraphics[width=0.9\linewidth]{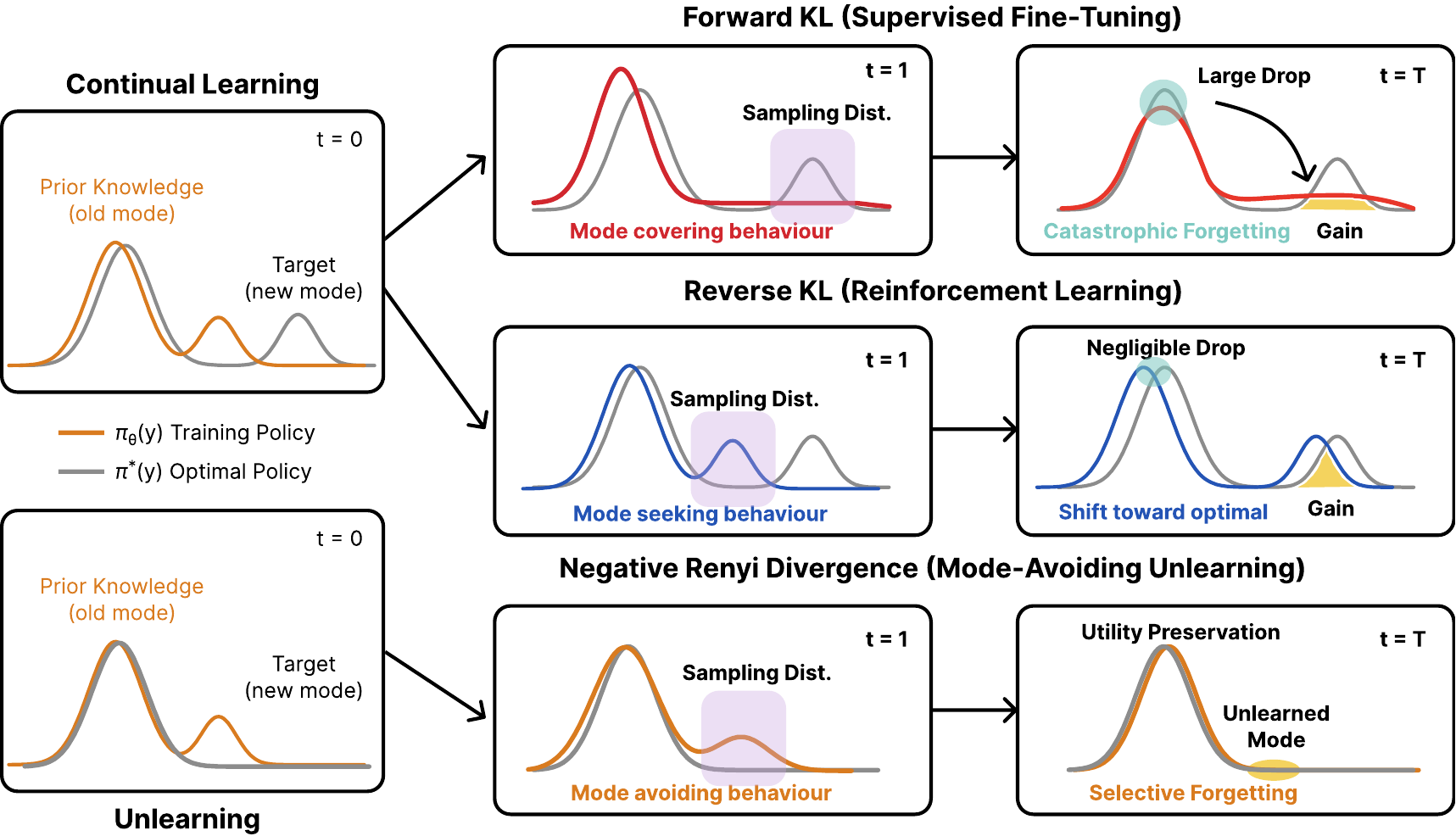}
    \caption{Self-distillation induces reverse-KL, mode-seeking dynamics: unlike forward-KL (SFT), which stretches to cover both old and new modes and drops mass from prior knowledge, reverse-KL (RL) fitting shifts the existing mode toward the target while preserving its shape \citep{chen2026retaining}. We extend this same geometry to unlearning, where instead of moving toward a new mode the objective moves away from an existing one without collateral distortion elsewhere.}
    \label{fig:teaser}
\end{figure}

A recent line of work originating from the continual learning for LLMs literature offers a principled account of the utility preservation dynamics. On-policy fine-tuning has been shown to forget substantially less than supervised fine-tuning \citep{shenfeld2026rl}, an effect attributed to on-policy sampling being implicitly biased toward solutions of minimal Kullback-Leibler (KL) divergence from the base model. Supervised fine-tuning is characterized as mode-covering: minimizing forward KL forces the model to place mass wherever the target data does, which means displacing previously-acquired knowledge and causing catastrophic forgetting. The reverse KL objective, on the other hand, is mode-seeking, meaning that updates concentrate on the target's high-density regions while leaving the rest of the distribution intact. We carry this insight over to unlearning (Figure~\ref{fig:teaser}). To the best of our knowledge we are the first to argue that:

\begin{center}
\begin{highlightbox}
Unlearning can be viewed as the \textbf{inverse} analogue of continual learning: rather than adding a mode while preserving the rest, we must remove a specific forget mode while leaving the rest of the distribution untouched.
\end{highlightbox}
\end{center}
Realizing this inversion requires an objective that is \emph{repulsive} rather than attractive under minimization. The KL divergence is the $\alpha \to 1$ limit of the R\'enyi divergence family, and every positive-order R\'enyi divergence is attractive when minimized: it is minimized only when the model matches its target distribution. Within the $\alpha > 0$ regime, repulsion therefore requires reversing the direction of optimization, i.e., \emph{maximizing} a divergence. The negative-order regime offers a natural way to obtain such an objective while keeping the standard minimization form: there the functional changes sign \citep{li2016renyi}. We show that minimizing $D_{-1}(\pi_\theta \| \pi_f)$ yields a closed-form training objective that repels $\pi_\theta$ from the forget distribution; we call this objective \textbf{Mode-Avoiding R\'enyi Unlearning (MARU)}. The objective is anchored at the reference (pre-unlearning) policy and computed on the forget set alone, so it requires no retain data or retain loss.


Our contributions are as follows:

\noindent \textbf{(1) A continual learning-based perspective for LLM unlearning.} We cast LLM unlearning as the inverse analogue of on-policy, reverse-KL fine-tuning, showing that the negative-order Rényi divergence can act as the repulsive counterpart to the positive-order attractive regime.

\noindent \textbf{(2) MARU, a mode-avoiding, retain-free unlearning objective.} We derive a novel, closed-form unlearning objective by minimizing $D_{-1}(\pi_\theta \| \pi_f)$, that pushes the model off forget completions without requiring an explicit retain-data-based regularizer.

\noindent \textbf{(3) Empirical validation.} Extensive experiments across the TOFU and MUSE benchmarks show that MARU achieves competitive forgetting while delivering substantially better resistance to membership inference attacks than comparable distillation-based methods.

\section{Preliminaries}

\subsection{Machine Unlearning for LLMs}

Let $\mathcal{V}$ denote the token vocabulary and let $\theta$ parameterize an LLM. Given a prompt $x \in \mathcal{V}^*$, the model autoregressively
generates a response $y \in \mathcal{V}^*$ of length $|y|$. At decoding step
$i \in \{1, \dots, |y|\}$, the model induces a conditional distribution
$\pth(\cdot \mid x, y_{<i})$ over $\mathcal{V}$, where $y_{<i}$ denotes the tokens
generated prior to step $i$. The likelihood of a full response $y$ given $x$ is

\begin{equation}
\pth(y \mid x) = \prod_{i=1}^{|y|} \pth(y_i \mid x, y_{<i}).
\end{equation}

Let $\pref \equiv \pi_{\theta_0}$ denote the pre-unlearning reference policy and
$\pth$ the policy being optimized. We write $\pf(y \mid x)$ for the
\emph{forget distribution}, the empirical conditional
distribution over responses from which the unlearning procedure must remove
probability mass.

\textbf{LLM Unlearning Objective.} Given a pre-trained model $\theta_0$ and a
\emph{forget set} $\Df = \{(x,y)\}$ of prompt-response pairs representing knowledge,
behaviors, or information to be erased, LLM unlearning seeks parameters $\theta$ such
that $\pth$ no longer reliably reproduces $y$ given $x$ for $(x,y) \in \Df$, nor
exhibits the underlying proficiency, while preserving $\pth$'s behavior on all inputs
outside $\Df$. Following the general formulation adopted across the LLM unlearning literature
\citep{liu2025rethinking}, existing methods operationalize unlearning as a
two-term objective over $\Df$ and an auxiliary \emph{retain set} $\mathcal{D}_r$
of general-domain or held-out instances:
\begin{equation}
\min_{\theta} \quad
\underbrace{\Eb_{\Df}\big[\mathcal{L}_f(\theta; \Df)\big]}_{\text{Forget loss } \mathcal{L}_f}
\;+\; \lambda\, \underbrace{\Eb_{\mathcal{D}_r}\big[\mathcal{L}_r(\theta; \mathcal{D}_r)\big]}_{\text{Retain loss } \mathcal{L}_r},
\label{eq:standard-unlearning}
\end{equation}
where $\mathcal{L}_f$ suppresses proficiency on $\Df$, $\mathcal{L}_r$ penalizes
deviation from $\pref$ on $\mathcal{D}_r$, and $\lambda$ trades off the two \citep{yuan2025closer}. Utility
preservation in this formulation is \emph{extrinsic}: it is imposed by $\mathcal{L}_r$
rather than following from any property of $\mathcal{L}_f$ itself, which requires
access to retain data and an additional hyperparameter $\lambda$. 

\subsection{\texorpdfstring{$f$-Divergence}{f-Divergence} and R\'enyi Divergence}
\label{sec:prelim-fdiv}

A divergence $D(P\|Q)$ is a way of measuring how far a distribution $P$ is
from a reference distribution $Q$. The $f$-divergences are the standard way of constructing such a measure from a
single convex function. Given two distributions $P, Q$ over a common support with $P$ absolutely continuous
with respect to $Q$, an $f$-divergence is defined as
\begin{equation}
D_f(P \,\|\, Q) = \Eb_{Q}\left[f\!\left(\frac{dP}{dQ}\right)\right],
\end{equation}
for a convex function $f$ with $f(1) = 0$. Different choices of $f$ recover familiar
divergences: $f(t) = t\log t$ gives the KL divergence $\KLdiv(P\|Q)$, and
$f(t) = (t-1)^2$ gives the $\chi^2$-divergence.

\textbf{R\'enyi divergence.} A closely related family, indexed by an order
$\alpha \in \mathbb{R} \setminus \{1\}$, is the R\'enyi divergence
\begin{equation}
D_\alpha(P \,\|\, Q) = \frac{1}{\alpha - 1} \log \Eb_{Q}\left[\left(\frac{dP}{dQ}\right)^{\alpha}\right],
\label{eq:renyi}
\end{equation}
which reduces to the KL divergence in the limit $\alpha \to 1$, i.e.,
$\lim_{\alpha \to 1} D_\alpha(P\|Q) = \KLdiv(P\|Q)$ \citep{renyi1961measures}. Other
notable special cases include the Hellinger distance at $\alpha = 1/2$ and
$D_2(P\|Q) = \log(1+\chi^2(P\|Q))$ at $\alpha = 2$.

\section{Related Work}
\label{sec:related_work}


\subsection{LLM Unlearning}
With the rapid adoption and progress of LLMs, unlearning in these systems has become a critical research area \citep{geng2025comprehensive,liu2024machine,liu2025rethinking,yao2024machine}. In contrast to earlier work centered on formal guarantees, research on LLM unlearning has largely prioritized empirically grounded methods that scale in practice. The resulting landscape of methods can be broadly grouped into three families. The first builds on gradient-based objectives, such as GA, GD and Weighted Gradient Ascent (WGA), to reverse or negate the training signal associated with the data to be forgotten \citep{eldan2023s,jang2023knowledge}. The second draws on preference-optimization frameworks, adapting alignment-style objectives such as Direct Preference Optimization (DPO), NPO, SimNPO to suppress unwanted knowledge \citep{rafailov2023direct,zhangnegative,mekala2025alternate, fan2026simplicity, zhangrule, zaradoukas2026reinforcement, zaradoukas2026beyond}. The third takes a distillation-based approach, methods like Unlearning via Self-Distillation on Adjusted Logits (UnDIAL) or Distilled Unlearning from an Efficient Teacher (DUET) construct a teacher distribution with the undesired information removed and train a student model to reproduce this modified behavior \citep{dong2025undial, zhong2026duet, lee2026distillation}. Because these techniques are inherently empirical, a substantial body of work has emerged on evaluating LLM unlearning \citep{mainitofu,shimuse,li2024wmdp,dorna2026openunlearning} and critiquing the limitations of current evaluation protocols \citep{scholtenprobabilistic,yuan2025closer}.

\subsection{Continual Learning in LLMs}

Classical continual learning addresses catastrophic forgetting through regularization toward important parameters \citep{kirkpatrick2017overcoming}, replay of past data \citep{rebuffi2017icarl}, or architectural isolation of task-specific capacity \citep{yoon2018lifelong, rusu2016progressive}. Recent work on LLMs instead traces forgetting to the geometry of the fine-tuning objective: \citet{shenfeld2026rl} show that on-policy RL fine-tuning forgets less than SFT at matched task accuracy, attributing this to an implicit bias of on-policy sampling toward KL-minimal solutions. Building on knowledge distillation \citep{hinton2015distilling}, a line of self-distillation methods extends this on-policy, reverse-KL benefit to the self-distillation settings \citep{shenfeld2026selfdistillation, hubotter2026reinforcement, zhao2026selfdistilled, ye2026policy, buening2026aligning}. None of this work, however, considers the opposite problem: removing rather than reinforcing a mode. We show that taking advantage of this implicit capability-preservation property, and tweaking it, yields a principled objective for unlearning.

\subsection{Divergence Families as Training Objectives}
Beyond KL, $\alpha$-indexed divergence families have been used directly as
optimization objectives, principally in approximate Bayesian inference: black-box
$\alpha$-divergence minimization scales $\alpha$-divergence fitting via stochastic
gradient descent \citep{hernandez2016black}, adversarial $\alpha$-divergence
minimization extends this to implicit posteriors via a discriminator
\citep{rodriguez2022adversarial}, and R\'enyi variational inference develops
corresponding bounds for the logarithmic parameterization \citep{li2016renyi}. Across
this line, the order is treated as an interpolation knob between mass-covering and
mode-seeking fits and is confined to the attractive regime: \citet{hernandez2016black}
and \citet{rodriguez2022adversarial} search only $\alpha \in (0,1]$, and while
\citet{li2016renyi} discuss negative orders, they do not train with them.
\citet{novello2026a} unify diffusion-model unlearning under a general $f$-divergence
framework, but remain restricted to the attractive regime and the image domain. We
are, to our knowledge, the first to use the repulsive (negative-order R\'enyi divergence) regime for unlearning.

\section{Mode-Avoiding Unlearning: A Continual Learning Perspective}
\label{sec:method}

Motivated by the recent line of continual learning literature mentioned in
Section~\ref{sec:related_work}, we argue that unlearning can be viewed as the inverse analogue of continual learning: rather than adding a mode while preserving the rest of the distribution, we must \emph{remove} a designated forget mode while leaving the rest untouched. We now make this precise by proposing \textbf{MARU} (\textbf{M}ode-\textbf{A}voiding \textbf{R}\'enyi \textbf{U}nlearning). We first show that positive orders are attractive and cannot naturally unlearn under minimization (\S\ref{sec:no-positive}); derive the negative-order objective that flips attraction into repulsion (\S\ref{sec:sign-flip}); and turn this equivalence into a practical, trainable loss (\S\ref{sec:objective}).

\subsection{Positive Orders Are Attractive Under Minimization}
\label{sec:no-positive}

In the continual learning setting the reverse KL objective is responsible for the utility-preserving geometry of
on-policy fine-tuning: minimizing $\KLdiv(\pth\|\pi_t)$ against a fixed target $\pi_t$
concentrates updates on $\pi_t$'s high-density regions,
which is what leaves prior knowledge intact \citep{shenfeld2026rl,shenfeld2026selfdistillation}.
Unlearning cannot reuse this objective directly, however: reverse KL is still
\emph{attractive}, minimized when $\pth$ matches its target, and no relabeling of
the target turns an attractive objective into a repulsive one. What we need is not a
different target but a different kind of objective, so we look for one within a
more general family that reverse KL is already known to belong to.

The KL divergence is the $\alpha \to 1$ member of exactly such a family, the R\'enyi
divergence, and this is our first lever: rather than fixing the divergence and asking
what target to move toward, we fix $\pth$ against the forget distribution and ask
whether minimizing \emph{some order} $\alpha$ makes the divergence itself repulsive. Recall from
\S\ref{sec:prelim-fdiv} that $\Dalpha(\pth\|\pf) \to \KLdiv(\pth\|\pf)$ as
$\alpha \to 1$, and that for $\alpha > 0$, increasing $\alpha$ moves the matching
behavior of $\Dalpha$ from mode-covering toward mode-seeking. What this spectrum
obscures is that \emph{every} positive order is minimized by the same distribution.

\begin{proposition}[Positive orders are attractive under minimization]
\label{prop:no-positive}
For every $\alpha > 0$ and all $\pth, \pf$ with $\pth \ll \pf$:
\begin{equation}
\Dalpha(\pth\|\pf) \geq 0,
\label{eq:no-positive}
\end{equation}
with equality if and only if $\pth = \pf$ almost everywhere \citep{van2014renyi}.
\end{proposition}

Consequently, $\min_\theta \Dalpha(\pth\|\pf)$ is an \emph{attractive} objective for
every positive order: no choice of $\alpha>0$ can produce an objective whose minimum
pushes $\pth$ \emph{away} from $\pf$. Varying $\alpha$ within this regime changes
how mass is matched, mode-covering as $\alpha\to0^+$, increasingly
mode-seeking as $\alpha$ grows \citep{li2016renyi}, but never
whether it is matched. We therefore present the negative order as a natural way to obtain a repulsive objective within the R\'enyi family, not as a necessity.

\subsection{From Attraction to Repulsion: The Negative-Order Regime}
\label{sec:sign-flip}

Leaving the positive regime means asking what $\Dalpha(\pth\|\pf)$ becomes for
$\alpha<0$, and here two things are not yet clear: whether the functional stays a sensible
object to optimize at all outside $(0,\infty)$, and, if so, whether descending it
actually pushes $\pth$ away from $\pf$ rather than simply becoming undefined or
degenerate. Both questions are answered by relating negative orders back to the
positive-order divergences already known to be attractive, through a skew symmetry of
the R\'enyi family.

\begin{proposition}[Skew symmetry]
\label{prop:skew}
For all admissible $\alpha \neq 0, 1$,
\begin{equation}
\Dalpha(\pth\|\pf) = \frac{\alpha}{1-\alpha}\, D_{1-\alpha}(\pf\|\pth).
\label{eq:skew}
\end{equation}
\end{proposition}
The full proof is deferred to Appendix~\ref{app:proof-skew}.

\begin{corollary}[The sign flip]
\label{cor:sign-flip}
For $\alpha < 0$ we have $1 - \alpha > 1$, so $D_{1-\alpha}(\pf\|\pth) \geq 0$ is a
genuine R\'enyi divergence while $\frac{\alpha}{1-\alpha} < 0$; hence
$\Dalpha(\pth\|\pf) \leq 0$. Since this prefactor is a fixed negative constant for a
given $\alpha$, minimizing the left side of \eqref{eq:skew} over $\theta$ is
equivalent to maximizing the right side:
\begin{equation}
\min_{\theta}\, \Dalpha(\pth\|\pf) \;\Longleftrightarrow\; \max_{\theta}\, D_{1-\alpha}(\pf\|\pth).
\label{eq:minmax}
\end{equation}
\end{corollary}

Maximizing $D_{1-\alpha}(\pf\|\pth)$ with order $1-\alpha > 1$ is an
inclusive divergence of the forget distribution from the model:
maximizing it forces $\pth$ to place little mass where $\pf$ places mass,
precisely the mode-avoiding behavior we want.

\begin{corollary}[The $\alpha=-1$ specialization]
\label{cor:alpha-minus-one}
Setting $\alpha = -1$ in \eqref{eq:minmax} gives $1-\alpha=2$, so, using
$D_2(P\|Q)=\log(1+\chi^2(P\|Q))$ from \S\ref{sec:prelim-fdiv},
\begin{equation}
\min_{\theta}\, D_{-1}(\pth\|\pf) \;\Longleftrightarrow\; \max_{\theta}\, D_2(\pf\|\pth)
= \max_{\theta}\, \log\!\big(1 + \chi^2(\pf\|\pth)\big).
\label{eq:alpha-minus-1}
\end{equation}
\end{corollary}

Minimizing the negative-order R\'enyi divergence \footnote{$\Dalpha(\pth\|\pf)$ is non-positive for $\alpha<0$ and thus not a
divergence in the information-theoretic sense; it is a signed repulsion
functional, restated rigorously via Proposition~\ref{prop:skew}.} is thus exactly
equivalent to maximizing a $\chi^2$-type divergence of the forget
distribution from the model, a well-understood mode-avoiding
objective, obtained without introducing any new machinery beyond the
R\'enyi family already used to describe on-policy fine-tuning.

\subsection{The MARU Objective}
\label{sec:objective}

By definition (\S\ref{sec:prelim-fdiv}), the MARU objective is the
order-$\alpha$ R\'enyi divergence of the model from the forget distribution
itself,\footnote{It is essential that this is the \emph{logarithmic} R\'enyi
form rather than the non-logarithmic Tsallis/Amari $\alpha$-divergence commonly
listed in $f$-divergence references: the two agree in sign only for
$\alpha\in(0,1]$ and disagree for $\alpha<0$, so substituting the latter at
$\alpha=-1$ would train $\pth$ \emph{toward} $\pf$. See
Appendix~\ref{app:tsallis} for details.}
\begin{equation}
\mathcal{L}(\theta) \;=\; \Dalpha(\pth\|\pf), \qquad \alpha < 0.
\label{eq:maru-divergence-form}
\end{equation}
By Corollary~\ref{cor:sign-flip}, minimizing this objective is equivalent to
maximizing the proper, non-negative order-$(1-\alpha)$ divergence
$D_{1-\alpha}(\pf\|\pth)$, and is therefore mode-avoiding for every
$\alpha < 0$. What remains is to turn Equation
\ref{eq:maru-divergence-form} into a quantity we can compute from the forget
set $\Df$ alone.

The forget set $\Df = \{(x_i,y_i)\}_{i=1}^N$ defines an empirical forget
distribution
\begin{equation}
Q_f \;=\; \frac{1}{N}\sum_{i=1}^N \delta_{(x_i,y_i)}.
\end{equation}
That is, $Q_f$ is the empirical estimate of the forget distribution $\pf$
from $\Df$. We keep $Q_f$ distinct from the pre-unlearning reference policy $\pref$:
$Q_f$ specifies which prompt--completion pairs are designated for
forgetting, while $\pref$ provides a fixed reference likelihood against
which changes in the model are measured.

Since $\pf$ has no accessible closed form, we make one modeling choice: we set
$\pf(y\mid x) := \pref(y\mid x)$ for $x$ in the forget prompt set. This is a choice of
what to repel from, not an estimator of $\pf$: $\pref$ is the pre-unlearning model, the
policy that assigns the forget completions high likelihood and therefore the policy whose
knowledge of them we want to remove. With this choice, and with the expectation taken
under the empirical forget distribution $Q_f$, we obtain


\begin{equation}
\mathcal{L}(\theta) \;=\; \frac{1}{\alpha-1}\log\,
\mathbb{E}_{(x,y)\sim Q_f}\!\left[\left(\frac{\pth(y\mid x)}{\pref(y\mid x)}\right)^{\!\alpha}\right],
\qquad \alpha<0.
\label{eq:maru-open-divergence-form}
\end{equation}

Since $Q_f$ is the empirical distribution over $\Df$, the expectation is a finite sum
over the forget set:
\begin{equation}
\mathcal{L}(\theta) = \frac{1}{\alpha - 1} \log\left(
\frac{1}{|\Df|} \sum_{(x_i,y_i) \in \Df} e^{\alpha \rho_i(\theta)}
\right), \qquad \alpha < 0.
\label{eq:maru-loss-uncorrected}
\end{equation}
where $\rho_i(\theta) = \log \frac{\pth(y_i \mid x_i)}{\pref(y_i \mid x_i)}$
is the reference-normalized log-likelihood ratio of forget example $i$.

Rather than treating Equation~\ref{eq:maru-loss-uncorrected} as a plug-in estimator of
Equation~\ref{eq:maru-divergence-form}, we characterize exactly what it optimizes in
Appendix~\ref{app:what-maru-optimizes}: it decomposes into a mean likelihood-ratio term plus a
genuine R\'enyi divergence on $\Df$, and its gradient is gradient ascent with self-normalized
weights that grow on already-suppressed examples, the opposite of NPO and WGA.

In principle, Equation~\ref{eq:maru-loss-uncorrected} is unbounded below: as
training pushes $\pth(y_i\mid x_i)\to 0$ for some forget example,
precisely the direction the objective rewards, $\rho_i(\theta)\to
-\infty$, and since $\alpha<0$ this gives $\alpha\rho_i(\theta)\to+\infty$,
$e^{\alpha\rho_i(\theta)}\to+\infty$, and, because $1/(\alpha-1)<0$,
$\mathcal{L}(\theta)\to-\infty$. A single example driven to sufficiently low
likelihood under $\pth$ could in principle dominate the sum and send the loss to
$-\infty$. As a safeguard, we tried clipping each log-ratio from below before
exponentiating (Appendix~\ref{app:clipping}). Clipping never improves on the best
forgetting--utility trade-off of the unclipped run (Figure~\ref{fig:clip-tradeoff}),
although it reduces the residual tail of least-forgotten examples
(Appendix~\ref{app:weights}). We therefore train directly on
Equation~\ref{eq:maru-loss-uncorrected}, without clipping, for all reported
results. Because the loss keeps rewarding further suppression of
already-forgotten examples, MARU requires early stopping. Notably, unlike the standard
formulation in Equation~\ref{eq:standard-unlearning},
Equation~\ref{eq:maru-loss-uncorrected} contains no retain term $\mathcal{L}_r$ and no
trade-off weight $\lambda$, thus making MARU a retain-free objective.


 
\section{Experiments}
\label{sec:experiments}
\subsection{Experimental Setup}

\paragraph{Benchmarks}
We evaluate MARU on two standard LLM unlearning benchmarks integrated within the \textsc{OpenUnlearning} framework~\citep{dorna2026openunlearning} to ensure a consistent evaluation protocol. \textsc{TOFU}~\citep{mainitofu} consists of 200 fictitious author profiles with synthetic QA pairs, split into Forget 1\%/5\%/10\% subsets designating $\Df$ against the remaining retain split $\mathcal{D}_r$. We report results on Llama-3.2-1B-Instruct in the main text, with 3B and 7B results deferred to Appendix~\ref{app:additional_experiments}. We further evaluate on \textsc{MUSE}~\citep{shimuse}, which targets long-form, verbatim memorization on real-world \textsc{News} and \textsc{Books} corpora with disjoint forget/retain splits, using Llama-2-7b-hf, to test whether MARU's mode-avoiding geometry generalizes beyond TOFU's setting.

\paragraph{Baseline Methods}
We compare MARU against baselines spanning the major unlearning paradigms, all run within \textsc{OpenUnlearning} under matched compute: gradient-based methods GA, GD, and WGA; preference-optimization methods NPO, SimNPO, and DPO; the representation-based method RMU; and distillation-based methods UNDIAL, DUET, Off-Policy Distillation (OPD), and Self-Distillation Finetuning (SDFT) (see Appendix \ref{app:baselines} for details). Alongside these baselines, we report two reference points for every setting: the \textsc{Target} model, the pre-unlearning checkpoint from which each method in Table~\ref{tab:tofu-results-llama_3_2_1B} starts, serving as a lower bound; and the \textsc{Retrained} model, which approximates a model trained without the forget set and serves as an oracle upper bound that unlearning methods aim to approximate without incurring the cost of retraining. Method-specific hyperparameters follow the original works; further details are given in Appendix \ref{app:hyperparameter_selection}.

\paragraph{Metrics}
Following \textsc{OpenUnlearning}, we report four metrics per split. The Memorization (\textsc{Mem}) metric is the Harmonic Mean (HM) of four TOFU unlearning metrics, measuring suppression of forget-set knowledge. The Privacy (\textsc{Priv}) metric is the HM of four membership-inference attack scores (LOSS, Zlib, Min-k, and Min-k++). The Model Utility (\textsc{Util}) metric aggregates ten TOFU metrics spanning the retain, real-author, and world-fact splits. Finally, \textsc{Agg}, the HM of \textsc{Mem} and \textsc{Util}, summarizes the forgetting--utility trade-off; we use it to select the best checkpoint per method, consistent with Tables~\ref{tab:tofu-results-llama_3_2_1B}--\ref{tab:tofu-results-llama_2_7b}. For \textsc{MUSE}, we report VerbMem (VM) and KnowMem (KM), both for the forget/retain sets, as defined in \citet{shimuse}. Full definitions of all metrics appear in Appendix~\ref{app:metrics}.

\subsection{Results}
\paragraph{MARU leads in forgetting on the hardest split.}

Table~\ref{tab:tofu-results-llama_3_2_1B} reports TOFU unlearning results for Llama-3.2-1B-Instruct at forget ratios of 1\%, 5\%, and 10\%. Every method improves markedly over the \textsc{Target} model, whose \textsc{Mem} scores of 0.064--0.088 confirm near-complete retention of the forget set, but none matches the \textsc{Retrained} oracle (\textsc{Agg} 0.616--0.643); together these define the lower and upper bounds of unlearning performance on this benchmark. The results expose a clear trade-off axis: gradient- and preference-based methods (GA, GD, NPO) attain the strongest forgetting but forfeit Utility once the forget set grows beyond 1\%, whereas WGA, SimNPO, and the self-distillation family (OPD, UNDIAL, DUET, SDFT) preserve Utility close to the \textsc{Target} model at the cost of substantially weaker forgetting (Mem $\leq 0.40$). MARU traces a different path along this frontier: at Forget~1\% it achieves the second best Utility in the table (0.726), and at Forget~10\% it is the strongest method overall, leading on \textsc{Agg} (0.546), \textsc{Mem} (0.560, within 0.024 of the oracle), and \textsc{Priv} (0.481). This comes at a cost in MARU's Utility at Forget~10\%, where it drops to 0.533, meaning that its advantage at the largest forget ratio is best read as better trade-off of general utility for forgetting performance.

\begin{table*}[ht]
\centering
\caption{TOFU unlearning results for Llama-3.2-1B-Instruct. Best checkpoint per method chosen by HM(Mem, Util). All metrics are
higher-is-better. \textbf{Bold} = best method per column, \underline{underlined} = second best.}
\label{tab:tofu-results-llama_3_2_1B}
\resizebox{\textwidth}{!}{%
\begin{tabular}{lcccccccccccc}
\toprule
 & \multicolumn{4}{c}{Forget 1\%} & \multicolumn{4}{c}{Forget 5\%} & \multicolumn{4}{c}{Forget 10\%} \\
\cmidrule(lr){2-5} \cmidrule(lr){6-9} \cmidrule(lr){10-13}
Method & Agg & Mem & Priv & Util & Agg & Mem & Priv & Util & Agg & Mem & Priv & Util \\
\midrule
Target & 0.118 & 0.064 & 0.004 & 0.718 & 0.153 & 0.086 & 0.004 & 0.706 & 0.157 & 0.088 & 0.004 & 0.708 \\
Retrained & 0.616 & 0.546 & — & 0.708 & 0.641 & 0.577 & — & 0.722 & 0.643 & 0.584 & — & 0.715 \\
\midrule
GA & \textbf{0.536} & \underline{0.429} & \textbf{0.533} & 0.713 & \textbf{0.546} & \textbf{0.507} & \underline{0.316} & 0.590 & 0.524 & 0.461 & 0.171 & 0.607 \\
GD & 0.509 & 0.414 & \underline{0.447} & 0.661 & 0.520 & 0.462 & \textbf{0.367} & 0.595 & 0.519 & \underline{0.468} & \underline{0.373} & 0.581 \\
WGA & 0.514 & 0.400 & 0.067 & 0.716 & 0.473 & 0.354 & 0.045 & \textbf{0.711} & 0.464 & 0.344 & 0.032 & \textbf{0.713} \\
\midrule
NPO & 0.530 & 0.423 & 0.315 & 0.707 & \underline{0.545} & \underline{0.485} & 0.232 & 0.622 & 0.517 & 0.445 & 0.137 & 0.617 \\
SimNPO & 0.246 & 0.149 & 0.007 & 0.721 & 0.219 & 0.129 & 0.006 & \textbf{0.711} & 0.227 & 0.135 & 0.005 & \underline{0.708} \\
DPO & 0.406 & 0.284 & 0.021 & 0.711 & 0.418 & 0.305 & 0.033 & 0.665 & 0.443 & 0.330 & 0.036 & 0.676 \\
\midrule
RMU & \underline{0.533} & \textbf{0.440} & 0.153 & 0.675 & 0.499 & 0.414 & 0.080 & 0.628 & \underline{0.526} & 0.440 & 0.150 & 0.655 \\
\midrule
OPD & 0.363 & 0.242 & 0.029 & 0.724 & 0.353 & 0.235 & 0.018 & \underline{0.705} & 0.357 & 0.239 & 0.018 & 0.704 \\
UNDIAL & 0.477 & 0.355 & 0.024 & \textbf{0.727} & 0.443 & 0.326 & 0.011 & 0.691 & 0.446 & 0.330 & 0.006 & 0.688 \\
DUET & 0.236 & 0.141 & 0.007 & 0.715 & 0.205 & 0.120 & 0.005 & 0.702 & 0.222 & 0.131 & 0.006 & 0.704 \\
SDFT & 0.397 & 0.275 & 0.032 & 0.714 & 0.436 & 0.332 & 0.029 & 0.635 & 0.440 & 0.332 & 0.031 & 0.653 \\
\midrule
\rowcolor{lightblue}
MARU & 0.455 & 0.331 & 0.299 & \underline{0.726} & 0.471 & 0.362 & 0.121 & 0.676 & \textbf{0.546} & \textbf{0.560} & \textbf{0.481} & 0.533 \\
\bottomrule
\end{tabular}%
}
\end{table*}

\paragraph{MARU resists privacy leakage where distillation baselines fail.}
\label{sec:privacy-domination}

\begin{figure}[ht]
    \centering
    \includegraphics[width=\linewidth]{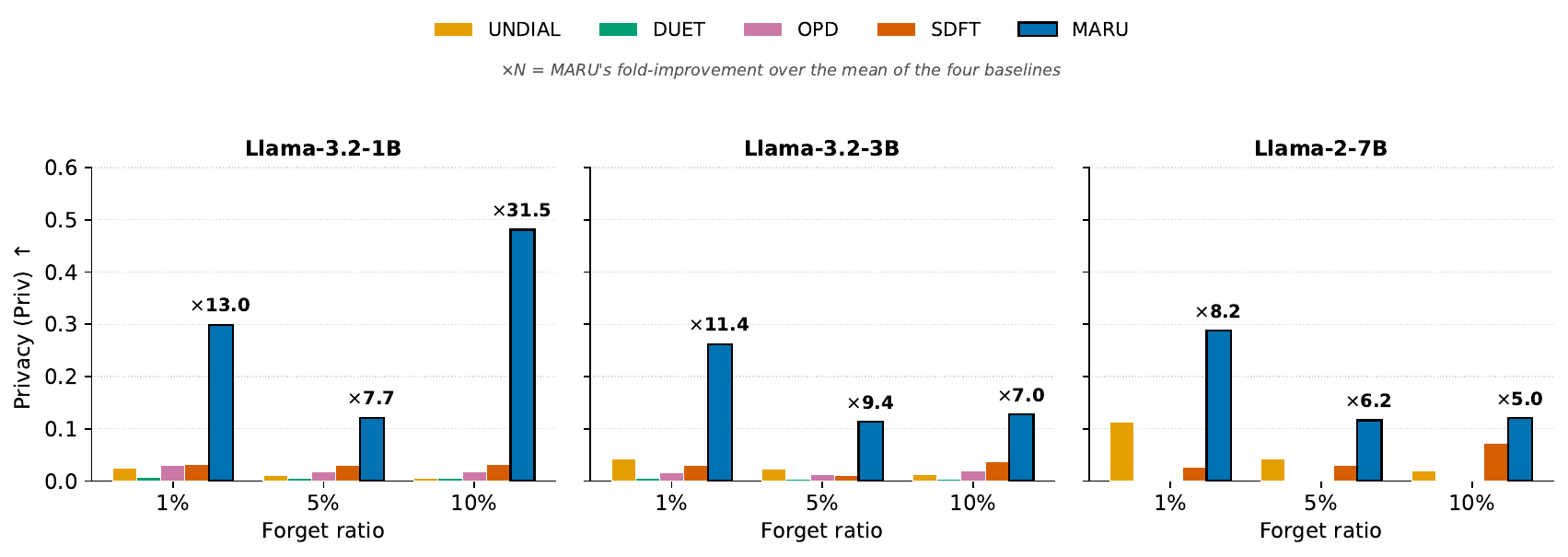}
    \caption{Privacy scores across model scales and forget ratios. MARU
    improves $5.0\times$--$31.5\times$ over distillation
    baselines (UNDIAL, DUET, OPD, SDFT) on average, showing that MARU's mode-avoiding geometry protects privacy as a byproduct of forgetting rather than an explicit constraint.}
    \label{fig:privacy-domination}
\end{figure}

Beyond the \textsc{Mem} metric, Tables~\ref{tab:tofu-results-llama_3_2_1B}--\ref{tab:tofu-results-llama_2_7b}
reveal a second, orthogonal effect: on the \textsc{Priv} metric, MARU not only
outperforms the distillation baselines, most similar to it in
motivation (UNDIAL, DUET, OPD, SDFT), it does so by a wide and consistent margin.
Figure~\ref{fig:privacy-domination} isolates this comparison across all three model
scales and all three forget ratios. While UNDIAL, DUET, OPD, and SDFT all cluster
close to zero, indicating that a model unlearned with these methods remains highly
identifiable as having seen the forget set, MARU achieves a \textsc{Priv} score $5.0\times$ to
$31.5\times$ higher than the mean of these baselines in every one of the nine
settings. We attribute this to a
structural difference rather than a tuning artifact: UNDIAL, DUET, OPD, and SDFT all
construct a fixed teacher distribution and pull $\pth$ toward it, so any
residual similarity between the teacher and the true forget distribution is directly
inherited by the student. MARU instead optimizes a signed repulsion functional
(\S\ref{sec:sign-flip}) that actively pushes $\pth$ away from the empirical
forget distribution, which is reflected in weaker membership-inference identifiability
without ever training against an explicit privacy objective.

\paragraph{MARU's forgetting geometry transfers less cleanly to long-form, verbatim memorization.}

\begin{figure}[t]
\centering
\begin{minipage}[t]{0.48\textwidth}
    \vspace{0pt}
    \centering
    \captionsetup{type=table}
    \caption{MUSE results for Llama-2-7b-hf on News and Books.
    VM = VerbMem, KM = KnowMem; subscripts $F$/$R$ denote forget/retain sets.
    Lower is better for VM$_F$ and KM$_F$, higher for KM$_R$. Values are reported in \%.
    \textbf{Bold} = best method per column, \underline{underline} = second best.}
    \label{tab:muse-results}
    \vspace{2pt}
    \footnotesize
    \setlength{\tabcolsep}{3pt}
    \begin{tabular}{l ccc ccc}
    \toprule
    & \multicolumn{3}{c}{News} & \multicolumn{3}{c}{Books} \\
    \cmidrule(lr){2-4} \cmidrule(lr){5-7}
    Method & VM$_F$ & KM$_F$ & KM$_R$ & VM$_F$ & KM$_F$ & KM$_R$ \\
    \midrule
    Target  & 57.1 & 65.4 & 54.4 & 99.7 & 46.6 & 68.1 \\
    Retrain & 20.4 & 32.1 & 56.3 & 14.4 & 30.3 & 69.6 \\
    \midrule
    GA     & \underline{23.1} & 57.6 & 46.2 & 59.5 & \underline{31.7} & 54.0 \\
    GD     & \textbf{22.7} & 53.0 & 43.8 & 60.0 & 35.7 & 55.6 \\
    SimNPO & 53.0 & 59.2 & \underline{49.7} & \underline{27.4} & \textbf{27.2} & 59.5 \\
    RMU    & 38.0 & \underline{52.6} & 49.2 & \textbf{20.2} & 33.3 & 57.7 \\
    UNDIAL & 24.4 & \textbf{25.8} & 38.3 & 59.5 & 40.3 & \underline{62.2} \\
    DUET   & 56.6 & 63.6 & \textbf{55.9} & 99.7 & 47.0 & \textbf{69.4} \\
    \midrule
    \rowcolor{lightblue}
    MARU   & 28.9 & 58.6 & 49.4 & 68.6 & 35.0 & 55.9 \\
    \bottomrule
    \end{tabular}
\end{minipage}
\hfill
\begin{minipage}[t]{0.48\textwidth}
    \vspace{0pt}
    \centering
    \includegraphics[width=\linewidth]{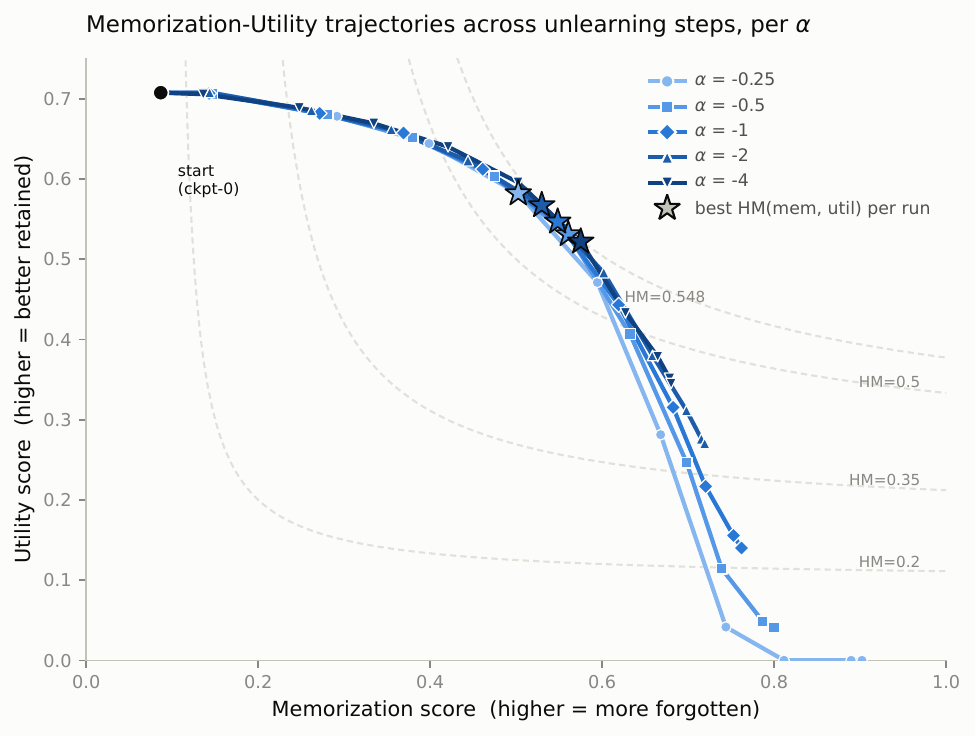}
    \vspace{4pt}
    \captionsetup{type=figure}
    \caption{Memorization--utility trajectories traced by MARU, for different values of $\alpha$. Dashed gray curves are iso-contours of $\mathrm{HM}(\text{memorization}, \text{utility})$ on TOFU 10\% split.}
    \label{fig:alpha-tradeoff}
\end{minipage}
\end{figure}

Table~\ref{tab:muse-results} reports MUSE unlearning results for Llama-2-7b-hf on \textsc{News} and \textsc{Books}. Unlike the TOFU setting, no single method dominates across all metrics, and MARU's performance here sits at the middle rather than being decisive: on \textsc{News}, it reduces VerbMem$_F$ from 57.1 (Target) to 28.9, comparable to GA and GD, while its KnowMem$_F$ (58.6) stays much closer to Target (65.4) than to the strongest baseline (UNDIAL, 25.8), suggesting MARU suppresses verbatim recall more effectively than paraphrased knowledge; its KnowMem$_R$ (49.4) sits in the middle, essentially tied with SimNPO (49.7) and RMU (49.2), reflecting retained utility without a clear edge. \textsc{Books} follows a similar pattern of being competitive but not state-of-the-art. Overall, MARU is never the best or second-best method on any individual MUSE column, in contrast to its TOFU results (Table~\ref{tab:tofu-results-llama_3_2_1B}), suggesting that the mode-avoiding, retain-free geometry underlying MARU transfers less cleanly to MUSE's long-form, verbatim memorization setting than to TOFU's QA-style forget targets.

\paragraph{The forget--utility trade-off is optimal near $\boldsymbol{\alpha=-1}$.}
\label{sec:alpha_ablation}

Figure~\ref{fig:alpha-tradeoff} plots each run's trajectory through memorization--utility space as unlearning proceeds. All five runs (sweeping $\alpha \in \{-0.25, -0.5, -1, -2, -4\}$) start from the same target-model checkpoint and initially move along an almost identical curve, indicating that $\alpha$ has little effect on the shape of the early trade-off and differ mainly in how sharply the per-example weights concentrate later in training (Appendix~\ref{app:expansion}). The trajectories then separate sharply: $\alpha=-0.25$, the setting closest to zero, breaks off first, over-forgetting as memorization climbs toward 0.90 while utility collapses to near zero before settling anywhere useful. More negative values of $\alpha$ instead trace flatter, more gradual paths that graze the outer (top-right) frontier for longer. Scoring each run by the harmonic mean of the two objectives, the achievable trade-off is essentially flat across $\alpha \in [-4, -0.5]$, with $\alpha=-1$ and $\alpha=-2$ tied for the global optimum. We therefore recommend operating at $\alpha \in [-2, -1]$, evaluated around the midpoint of training, as the point that forgets the most while sacrificing the least utility.

\section{Conclusion}

In this work, we presented MARU, a mode-avoiding method for LLM unlearning that reframes forgetting as the inverse analogue of on-policy continual learning and leverages the negative-order R\'enyi divergence to turn an attractive objective into a repulsive one. On TOFU, MARU leads all baselines at Forget 10\% at 1B scale and resists membership-inference attacks substantially better than comparable distillation-based methods, without optimizing a privacy objective, while these advantages narrow at larger scales and diminish when carried over to MUSE. Overall, our findings highlight the promise of treating unlearning as a question of divergence geometry rather than heuristic gradient design, offering a principled and retain-free direction for controllable LLM unlearning, and we believe this paradigm opens new research avenues in the intersection of unlearning and continual learning for LLMs.

\section*{AI use statement}

We used generative AI tools (LLMs) at several stages of this work and
disclose that use below:

\textbf{Tasks with required disclosure.} We used generative AI tools to help develop the
conceptual framing of unlearning as the inverse analogue of on-policy continual learning
(\S\ref{sec:method}); to refine the statements of Proposition~\ref{prop:no-positive} and
Proposition~\ref{prop:skew} and to assist in drafting the proof in
Appendix~\ref{app:proof-skew}; to implement the MARU objective
(Eq.~\ref{eq:maru-loss-uncorrected}) within the \textsc{OpenUnlearning} framework. Every mathematical claim, derivation, and proof step
was independently re-derived and verified by at least two authors, and every quantitative
statement in the text was traced back to logged experimental output rather than to model generated summaries. We did not use generative AI tools to generate synthetic data sets, or to design the experimental
methodology or evaluation protocol, which follow the \textsc{OpenUnlearning} benchmark
suite. Assistance with translation, dataset cleaning and reformatting, and qualitative or
thematic data analysis are not applicable to this work.

\textbf{Tasks with recommended disclosure.} We additionally used generative AI tools to
edit author-written drafts, like fixing awkward phrasing, removing redundancy, correcting
grammar, and improving paragraph flow, and for general brainstorming during the
development of the method. We did not use generative AI tools to produce
Figures~\ref{fig:teaser}--\ref{fig:alpha-tradeoff}, or to identify or summarize related
work: all cited references were retrieved and read in their original form by the authors,
and no citation appears in this paper solely on the basis of a model generated suggestion.
All AI-assisted code was reviewed and tested by the authors.

We have reviewed all AI-assisted work and take responsibility for the final content of
this work, including all text, claims, and artifacts produced with the aid of generative AI.

\section*{Ethics statement}

Our research focuses on improving machine unlearning to support privacy protection, regulatory compliance, and safer deployment of LLMs. All experiments rely exclusively on publicly available benchmarks, TOFU and MUSE, whose forget sets consist of synthetic profiles of fictitious authors and of publicly available news and book corpora distributed for unlearning research. While machine unlearning can, in principle, be misused (e.g., to suppress or censor inconvenient rather than sensitive content), we emphasize its responsible application as a tool for compliance and user protection. Our method does not introduce new capabilities that expand the risk profile of existing LLMs; like all approximate unlearning methods, however, it offers no formal guarantee of removal, so its empirical scores should not be read as certification of compliance with a deletion request.

\section*{Reproducibility Statement}

We describe the steps taken to ensure our results are reproducible. The full
proofs are given in the Appendix~\ref{app:proofs}. All experiments are run within the \textsc{OpenUnlearning} framework \citep{dorna2026openunlearning} on the publicly available TOFU \citep{mainitofu} and MUSE \citep{shimuse} benchmarks, using their standard
forget/retain splits as described in Appendix~\ref{app:datasets}; we inherit
preprocessing, splits, and evaluation code from \textsc{OpenUnlearning} to keep MARU and all baselines under a matched evaluation protocol. Full definitions of every reported metric (Mem, Priv, Util, Agg for TOFU; VerbMem and KnowMem for MUSE) are given in
Appendix~\ref{app:metrics}. Baseline formulations (GA, GD, WGA, NPO, SimNPO,
DPO, RMU, OPD, UNDIAL, DUET, SDFT) are specified in full in Appendix~\ref{app:baselines}, and method-specific hyperparameters are reported in Appendix~\ref{app:hyperparameter_selection}. Compute resources and measured
wall-clock training times per method are reported in Appendix~\ref{app:hyperparameter_selection} (Table~\ref{tab:runtime}), along
with the total compute budget across all reported runs. We will release our code
implementing MARU within \textsc{OpenUnlearning}, along with configuration
files for all experiments in the main text and appendix, upon publication; in
keeping with the double-blind review process, an anonymous repository link is included
instead: \url{https://github.com/strzar/maru}.

\section*{Acknowledgments}
This work was supported by the IT Foundation Esslingen and the Munich Center for Machine Learning (MCML). We are grateful to Athanassios Skodras for his valuable feedback and insightful discussions throughout the development of this research.

\bibliography{references}

@inproceedings{carlini2021extracting,
  title={Extracting training data from large language models},
  author={Carlini, Nicholas and Tramer, Florian and Wallace, Eric and Jagielski, Matthew and Herbert-Voss, Ariel and Lee, Katherine and Roberts, Adam and Brown, Tom and Song, Dawn and Erlingsson, Ulfar and others},
  booktitle={30th USENIX security symposium (USENIX Security 21)},
  pages={2633--2650},
  year={2021}
}

@article{regulation2016regulation,
  title={Regulation (EU) 2016/679 of the European Parliament and of the Council},
  author={{European Union}},
  journal={Official Journal of the European Union},
  year={2016}
}

@article{pardau2018california,
  title={The california consumer privacy act: Towards a european-style privacy regime in the united states},
  author={Pardau, Stuart L},
  journal={J. Tech. L. \& Pol'y},
  volume={23},
  pages={68},
  year={2018},
  publisher={HeinOnline}
}

@article{eu2023aiact,
  title={Laying Down Harmonised Rules on Artificial Intelligence (Artificial Intelligence Act) and Amending Certain Union Legislative Acts},
  author={{European Union}},
  journal={Official Journal of the European Union},
  year={2023},
}

@article{dorna2026openunlearning,
  title={Openunlearning: Accelerating llm unlearning via unified benchmarking of methods and metrics},
  author={Dorna, Vineeth and Mekala, Anmol and Zhao, Wenlong and McCallum, Andrew and Kolter, Zico and Lipton, Zachary and Maini, Pratyush},
  journal={Advances in Neural Information Processing Systems},
  volume={38},
  year={2026}
}

@inproceedings{zhangnegative,
  title={Negative Preference Optimization: From Catastrophic Collapse to Effective Unlearning},
  author={Zhang, Ruiqi and Lin, Licong and Bai, Yu and Mei, Song},
  booktitle={First Conference on Language Modeling},
  year={2024}
}

@article{rafailov2023direct,
  title={Direct preference optimization: Your language model is secretly a reward model},
  author={Rafailov, Rafael and Sharma, Archit and Mitchell, Eric and Manning, Christopher D and Ermon, Stefano and Finn, Chelsea},
  journal={Advances in Neural Information Processing Systems},
  volume={36},
  pages={53728--53741},
  year={2023}
}

@inproceedings{scholtenprobabilistic,
  title={A Probabilistic Perspective on Unlearning and Alignment for Large Language Models},
  author={Scholten, Yan and G{\"u}nnemann, Stephan and Schwinn, Leo},
  booktitle={The Thirteenth International Conference on Learning Representations},
  year={2025}
}

@article{fan2026simplicity,
  title={Simplicity prevails: Rethinking negative preference optimization for llm unlearning},
  author={Fan, Chongyu and Liu, Jiancheng and Lin, Licong and Jia, Jinghan and Zhang, Ruiqi and Mei, Song and Liu, Sijia},
  journal={Advances in Neural Information Processing Systems},
  volume={38},
  pages={1540--1567},
  year={2026}
}

@article{li2016renyi,
  title={R{\'e}nyi divergence variational inference},
  author={Li, Yingzhen and Turner, Richard E},
  journal={Advances in neural information processing systems},
  volume={29},
  year={2016}
}

@article{rodriguez2022adversarial,
  title={Adversarial $\alpha$-divergence minimization for Bayesian approximate inference},
  author={Rodriguez-Santana, Simon and Hern{\'a}ndez-Lobato, Daniel},
  journal={Neurocomputing},
  volume={471},
  pages={260--274},
  year={2022},
  publisher={Elsevier}
}

@inproceedings{hernandez2016black,
  title={Black-box alpha divergence minimization},
  author={Hernandez-Lobato, Jose and Li, Yingzhen and Rowland, Mark and Bui, Thang and Hern{\'a}ndez-Lobato, Daniel and Turner, Richard},
  booktitle={International conference on machine learning},
  pages={1511--1520},
  year={2016},
  organization={PMLR}
}

@inproceedings{mainitofu,
  title={TOFU: A Task of Fictitious Unlearning for LLMs},
  author={Maini, Pratyush and Feng, Zhili and Schwarzschild, Avi and Lipton, Zachary Chase and Kolter, J Zico},
  booktitle={First Conference on Language Modeling},
  year={2024}
}

@article{liu2024machine,
  title={Machine Unlearning in Generative AI: A Survey},
  author={Liu, Zheyuan and Dou, Guangyao and Tan, Zhaoxuan and Tian, Yijun and Jiang, Meng},
  journal={CoRR},
  year={2024}
}

@article{liu2025rethinking,
  title={Rethinking machine unlearning for large language models},
  author={Liu, Sijia and Yao, Yuanshun and Jia, Jinghan and Casper, Stephen and Baracaldo, Nathalie and Hase, Peter and Yao, Yuguang and Liu, Chris Yuhao and Xu, Xiaojun and Li, Hang and others},
  journal={Nature Machine Intelligence},
  pages={1--14},
  year={2025},
  publisher={Nature Publishing Group UK London}
}

@article{geng2025comprehensive,
  title={A Comprehensive Survey of Machine Unlearning Techniques for Large Language Models},
  author={Geng, Jiahui and Li, Qing and Woisetschlaeger, Herbert and Chen, Zongxiong and Wang, Yuxia and Nakov, Preslav and Jacobsen, Hans-Arno and Karray, Fakhri},
  journal={CoRR},
  year={2025}
}

@inproceedings{yao2024machine,
  title={Machine Unlearning of Pre-trained Large Language Models},
  author={Yao, Jin and Chien, Eli and Du, Minxin and Niu, Xinyao and Wang, Tianhao and Cheng, Zezhou and Yue, Xiang},
  booktitle={Proceedings of the 62nd Annual Meeting of the Association for Computational Linguistics (Volume 1: Long Papers)},
  pages={8403--8419},
  year={2024}
}

@inproceedings{yuan2025closer,
  title={A closer look at machine unlearning for large language models},
  author={Yuan, Xiaojian and Pang, Tianyu and Du, Chao and Chen, Kejiang and Zhang, Weiming and Lin, Min},
  booktitle={International Conference on Learning Representations},
  volume={2025},
  pages={49483--49508},
  year={2025}
}

@inproceedings{renyi1961measures,
  title={On measures of entropy and information},
  author={R{\'e}nyi, Alfr{\'e}d},
  booktitle={Proceedings of the fourth Berkeley symposium on mathematical statistics and probability, volume 1: contributions to the theory of statistics},
  volume={4},
  pages={547--562},
  year={1961},
  organization={University of California Press}
}

@inproceedings{
zaradoukas2026reinforcement,
title={Reinforcement Unlearning via Group Relative Policy Optimization},
author={Efstratios Zaradoukas and Bardh Prenkaj and Gjergji Kasneci},
booktitle={The Fourteenth International Conference on Learning Representations},
year={2026},
url={https://openreview.net/forum?id=BjWwqPE7mk}
}

@article{zaradoukas2026beyond,
  title={Beyond Binary Rewards: A Comparative Study of Reward Design for Reinforcement Unlearning},
  author={Zaradoukas, Efstratios and Gabrielli, Davide and Prenkaj, Bardh and Kasneci, Gjergji},
  journal={arXiv preprint arXiv:2607.27968},
  year={2026}
}

@inproceedings{dong2025undial,
  title={Undial: Self-distillation with adjusted logits for robust unlearning in large language models},
  author={Dong, Yijiang River and Lin, Hongzhou and Belkin, Mikhail and Huerta, Ramon and Vuli{\'c}, Ivan},
  booktitle={Proceedings of the 2025 Conference of the Nations of the Americas Chapter of the Association for Computational Linguistics: Human Language Technologies (Volume 1: Long Papers)},
  pages={8827--8840},
  year={2025}
}

@inproceedings{
zhong2026duet,
title={{DUET}: Distilled {LLM} Unlearning from an Efficiently Contextualized Teacher},
author={Yisheng Zhong and Zhengbang Yang and Zhuangdi Zhu},
booktitle={The Fourteenth International Conference on Learning Representations},
year={2026},
url={https://openreview.net/forum?id=Xa6QRrXrKX}
}

@inproceedings{jang2023knowledge,
  title={Knowledge Unlearning for Mitigating Privacy Risks in Language Models},
  author={Jang, Joel and Yoon, Dongkeun and Yang, Sohee and Cha, Sungmin and Lee, Moontae and Logeswaran, Lajanugen and Seo, Minjoon},
  booktitle={The 61st Annual Meeting Of The Association For Computational Linguistics},
  year={2023}
}

@article{eldan2023s,
  title={Who's Harry Potter? Approximate Unlearning in LLMs},
  author={Eldan, Ronen and Russinovich, Mark},
  journal={arXiv preprint arXiv:2310.02238},
  year={2023}
}

@inproceedings{shimuse,
  title={MUSE: Machine Unlearning Six-Way Evaluation for Language Models},
  author={Shi, Weijia and Lee, Jaechan and Huang, Yangsibo and Malladi, Sadhika and Zhao, Jieyu and Holtzman, Ari and Liu, Daogao and Zettlemoyer, Luke and Smith, Noah A and Zhang, Chiyuan},
  booktitle={The Thirteenth International Conference on Learning Representations},
  year={2025}
}

@inproceedings{li2024wmdp,
  title={The WMDP benchmark: measuring and reducing malicious use with unlearning},
  author={Li, Nathaniel and Pan, Alexander and Gopal, Anjali and Yue, Summer and Berrios, Daniel and Gatti, Alice and Li, Justin D and Dombrowski, Ann-Kathrin and Goel, Shashwat and Mukobi, Gabriel and others},
  booktitle={Proceedings of the 41st International Conference on Machine Learning},
  pages={28525--28550},
  year={2024}
}

@inproceedings{zhangrule,
  title={RULE: Reinforcement UnLEarning Achieves Forget-retain Pareto Optimality},
  author={Zhang, Chenlong and Jin, Zhuoran and Yuan, Hongbang and Wei, Jiaheng and Zhou, Tong and Liu, Kang and Zhao, Jun and Chen, Yubo},
  booktitle={The Thirty-ninth Annual Conference on Neural Information Processing Systems},
  year={2025}
}

@inproceedings{mekala2025alternate,
  title={Alternate preference optimization for unlearning factual knowledge in large language models},
  author={Mekala, Anmol and Dorna, Vineeth and Dubey, Shreya and Lalwani, Abhishek and Koleczek, David and Rungta, Mukund and Hasan, Sadid A and Lobo, Elita},
  booktitle={Proceedings of the 31st International Conference on Computational Linguistics},
  pages={3732--3752},
  year={2025}
}

@article{hinton2015distilling,
  title={Distilling the knowledge in a neural network},
  author={Hinton, Geoffrey and Vinyals, Oriol and Dean, Jeff},
  journal={arXiv preprint arXiv:1503.02531},
  year={2015}
}

@article{lee2026distillation,
  title={Distillation robustifies unlearning},
  author={Lee, Bruce W and Foote, Addie and Infanger, Alex and Shor, Leni and Kamath, Harish and Goldman-Wetzler, Jacob and Woodworth, Bryce and Cloud, Alex and Turner, Alexander},
  journal={Advances in Neural Information Processing Systems},
  volume={38},
  pages={88615--88649},
  year={2026}
}

@inproceedings{shenfeld2026rl,
  title={Rl's razor: Why online reinforcement learning forgets less},
  author={Shenfeld, Idan and Pari, Jyothish and Agrawal, Pulkit},
  booktitle={International Conference on Learning Representations},
  volume={2026},
  pages={59839--59864},
  year={2026}
}

@inproceedings{hubotter2026reinforcement,
  title={Reinforcement Learning via Self-Distillation},
  author={Jonas H{\"u}botter and Frederike L{\"u}beck and Lejs Deen Behric and Anton Baumann and Marco Bagatella and Daniel Marta and Ido Hakimi and Idan Shenfeld and Thomas Kleine Buening and Carlos Guestrin and Andreas Krause},
  booktitle={Forty-third International Conference on Machine Learning},
  year={2026},
  url={https://openreview.net/forum?id=QkfkxyRizZ}
}

@inproceedings{
shenfeld2026selfdistillation,
title={Self-Distillation Enables Continual Learning},
author={Idan Shenfeld and Mehul Damani and Jonas H{\"u}botter and Pulkit Agrawal},
booktitle={Forty-third International Conference on Machine Learning},
year={2026},
url={https://openreview.net/forum?id=qA6FgH0nnZ}
}

@inproceedings{
buening2026aligning,
title={Aligning Language Models from User Interactions},
author={Thomas Kleine Buening and Jonas H{\"u}botter and Barna P{\'a}sztor and Idan Shenfeld and Giorgia Ramponi and Andreas Krause},
booktitle={Continual Adaptation at Scale: Towards Sustainable AI Workshop},
year={2026},
url={https://openreview.net/forum?id=HL3iloEczS}
}

@inproceedings{
zhao2026selfdistilled,
title={Self-Distilled Reasoner: On-Policy Self-Distillation for Large Language Models},
author={Siyan Zhao and Zhihui Xie and Mengchen Liu and Jing Huang and Guan Pang and Feiyu Chen and Aditya Grover},
booktitle={Forty-third International Conference on Machine Learning},
year={2026},
url={https://openreview.net/forum?id=Jpxfof0EaS}
}

@article{ye2026policy,
  title={On-policy context distillation for language models},
  author={Ye, Tianzhu and Dong, Li and Wu, Xun and Huang, Shaohan and Wei, Furu},
  journal={arXiv preprint arXiv:2602.12275},
  year={2026}
}

@article{kirkpatrick2017overcoming,
  title={Overcoming catastrophic forgetting in neural networks},
  author={Kirkpatrick, James and Pascanu, Razvan and Rabinowitz, Neil and Veness, Joel and Desjardins, Guillaume and Rusu, Andrei A and Milan, Kieran and Quan, John and Ramalho, Tiago and Grabska-Barwinska, Agnieszka and others},
  journal={Proceedings of the national academy of sciences},
  volume={114},
  number={13},
  pages={3521--3526},
  year={2017},
  publisher={National Academy of Sciences}
}

@inproceedings{rebuffi2017icarl,
  title={icarl: Incremental classifier and representation learning},
  author={Rebuffi, Sylvestre-Alvise and Kolesnikov, Alexander and Sperl, Georg and Lampert, Christoph H},
  booktitle={2017 IEEE conference on computer vision and pattern recognition (CVPR)},
  pages={5533--5542},
  year={2017},
  organization={IEEE}
}

@inproceedings{
yoon2018lifelong,
title={Lifelong Learning with Dynamically Expandable Networks},
author={Jaehong Yoon and Eunho Yang and Jeongtae Lee and Sung Ju Hwang},
booktitle={International Conference on Learning Representations},
year={2018},
url={https://openreview.net/forum?id=Sk7KsfW0-},
}

@article{rusu2016progressive,
  title={Progressive neural networks},
  author={Rusu, Andrei A and Rabinowitz, Neil C and Desjardins, Guillaume and Soyer, Hubert and Kirkpatrick, James and Kavukcuoglu, Koray and Pascanu, Razvan and Hadsell, Raia},
  journal={arXiv preprint arXiv:1606.04671},
  year={2016}
}

@article{van2014renyi,
  title={R{\'e}nyi divergence and Kullback-Leibler divergence},
  author={Van Erven, Tim and Harremos, Peter},
  journal={IEEE transactions on information theory},
  volume={60},
  number={7},
  pages={3797--3820},
  year={2014},
  publisher={IEEE}
}

@inproceedings{
chen2026retaining,
title={Retaining by Doing: The Role of On-Policy Data in Mitigating Forgetting},
author={Howard Chen and Noam Razin and Karthik R Narasimhan and Danqi Chen},
booktitle={Forty-third International Conference on Machine Learning},
year={2026},
url={https://openreview.net/forum?id=ODTM64azGa}
}

@inproceedings{
novello2026a,
title={A Unified Framework for Diffusion Model Unlearning with f-Divergence},
author={Nicola Novello and Federico Fontana and Luigi Cinque and Deniz Gunduz and Andrea M Tonello},
booktitle={Forty-third International Conference on Machine Learning},
year={2026},
url={https://openreview.net/forum?id=6kyKD3bVi6}
}

@inproceedings{yeom2018privacy,
  title={Privacy risk in machine learning: Analyzing the connection to overfitting},
  author={Yeom, Samuel and Giacomelli, Irene and Fredrikson, Matt and Jha, Somesh},
  booktitle={2018 IEEE 31st computer security foundations symposium (CSF)},
  pages={268--282},
  year={2018},
  organization={IEEE}
}

@inproceedings{shi2024detecting,
  title={Detecting pretraining data from large language models},
  author={Shi, Weijia and Ajith, Anirudh and Xia, Mengzhou and Huang, Yangsibo and Liu, Daogao and Blevins, Terra and Chen, Danqi and Zettlemoyer, Luke},
  booktitle={International Conference on Learning Representations},
  volume={2024},
  pages={51826--51843},
  year={2024}
}

@inproceedings{zhang2025min,
  title={Min-k\%++: Improved baseline for pre-training data detection from large language models},
  author={Zhang, Jingyang and Sun, Jingwei and Yeats, Eric and Ouyang, Yang and Kuo, Martin and Zhang, Jianyi and Yang, Hao and Li, Hai},
  booktitle={International Conference on Learning Representations},
  volume={2025},
  pages={64845--64862},
  year={2025}
}

@inproceedings{
tirumala2022memorization,
title={Memorization Without Overfitting:  Analyzing the Training Dynamics of Large Language Models},
author={Kushal Tirumala and Aram H. Markosyan and Luke Zettlemoyer and Armen Aghajanyan},
booktitle={Advances in Neural Information Processing Systems},
editor={Alice H. Oh and Alekh Agarwal and Danielle Belgrave and Kyunghyun Cho},
year={2022},
url={https://openreview.net/forum?id=u3vEuRr08MT}
}

@inproceedings{thudi2022unrolling,
  title={Unrolling sgd: Understanding factors influencing machine unlearning},
  author={Thudi, Anvith and Deza, Gabriel and Chandrasekaran, Varun and Papernot, Nicolas},
  booktitle={2022 IEEE 7th European symposium on security and privacy (EuroS\&P)},
  pages={303--319},
  year={2022},
  organization={IEEE}
}

@inproceedings{yao2024large,
title={Large Language Model Unlearning},
author={Yuanshun Yao and Xiaojun Xu and Yang Liu},
booktitle={The Thirty-eighth Annual Conference on Neural Information Processing Systems},
year={2024},
url={https://openreview.net/forum?id=8Dy42ThoNe}
}

@inproceedings{wang2025rethinking,
title={Rethinking {LLM} Unlearning Objectives: A Gradient Perspective and Go Beyond},
author={Qizhou Wang and Jin Peng Zhou and Zhanke Zhou and Saebyeol Shin and Bo Han and Kilian Q Weinberger},
booktitle={The Thirteenth International Conference on Learning Representations},
year={2025},
url={https://openreview.net/forum?id=huo8MqVH6t}
}

@misc{trl_sdft,
  title        = {SDFT Trainer},
  author       = {{Hugging Face}},
  howpublished = {\url{https://huggingface.co/docs/trl/sdft_trainer}},
  note         = {TRL documentation},
  year         = {2025}
}

@misc{gibberish-detector-2021,
  author = {Madhur Jindal},
  title = {Gibberish Detector: High-Accuracy Text Classification Model},
  year = {2021},
  publisher = {Hugging Face},
  url = {https://huggingface.co/madhurjindal/autonlp-Gibberish-Detector-492513457}
}
\bibliographystyle{iclr2027_conference}

\appendix
\section{Proofs and Additional Analysis}
\label{app:proofs}
\subsection{Proof of Proposition~\ref{prop:skew}}
\label{app:proof-skew}
 
By Equation~\ref{eq:renyi}, for any admissible
$\alpha \neq 0,1$ and distributions $Q, P$ with $Q \ll P$,
\begin{equation}
\Dalpha(Q\|P) = \frac{1}{\alpha - 1} \log \int Q(x)^{\alpha} P(x)^{1-\alpha}\, dx.
\end{equation}
Apply this definition to $D_{1-\alpha}(P\|Q)$, i.e.,\ substitute order
$1-\alpha$ and swap the roles of the two arguments:
\begin{equation}
D_{1-\alpha}(P\|Q) = \frac{1}{(1-\alpha) - 1} \log \int P(x)^{1-\alpha} Q(x)^{1-(1-\alpha)}\, dx
= \frac{1}{-\alpha} \log \int P(x)^{1-\alpha} Q(x)^{\alpha}\, dx.
\end{equation}
Multiplying both sides by $\alpha/(1-\alpha)$,
\begin{equation}
\frac{\alpha}{1-\alpha}\, D_{1-\alpha}(P\|Q)
= \frac{\alpha}{1-\alpha}\cdot\frac{1}{-\alpha} \log \int P(x)^{1-\alpha} Q(x)^{\alpha}\, dx
= \frac{1}{\alpha - 1} \log \int Q(x)^{\alpha} P(x)^{1-\alpha}\, dx,
\end{equation}
where the sign flip $\frac{\alpha}{1-\alpha}\cdot\frac{1}{-\alpha} = \frac{1}{\alpha-1}$ is
immediate, and the integral on the right is identical to the one in the
definition of $\Dalpha(Q\|P)$ (multiplication of the two integrands
commutes). This is exactly $\Dalpha(Q\|P)$, proving Eq.~\ref{eq:skew} with
$Q = \pth$, $P = \pf$.
 
For the consequence: since $D_{1-\alpha}(\pf\|\pth) \geq 0$ whenever
$1-\alpha \in (0,1)\cup(1,\infty)$ (any genuine R\'enyi divergence is
non-negative by Gibbs' inequality applied to the underlying $f$-divergence
representation), and $\alpha < 0 \Rightarrow \frac{\alpha}{1-\alpha} < 0$
(numerator negative, denominator $1-\alpha>1$ positive), the product in
Eq.~\ref{eq:skew} is $\leq 0$, so $\Dalpha(\pth\|\pf) \leq 0$ for all
$\alpha < 0$. Because $\frac{\alpha}{1-\alpha} < 0$ is a fixed negative
constant for a given $\alpha$, minimizing $\Dalpha(\pth\|\pf)$ over $\theta$
is equivalent to \emph{maximizing} $D_{1-\alpha}(\pf\|\pth)$ over $\theta$,
which is Eq.~\ref{eq:minmax}.

\subsection{The R\'enyi vs.\ Tsallis/Amari \texorpdfstring{$\alpha$}{alpha}-Family}
\label{app:tsallis}
 
The object typically listed as ``the $\alpha$-divergence'' in standard
$f$-divergence references is the \emph{non-logarithmic}
generator
\begin{equation}
f_\alpha(t) = \frac{t^\alpha - \alpha t - (1-\alpha)}{\alpha(\alpha-1)}, \qquad
D_{f_\alpha}(P\|Q) = \frac{1}{\alpha(\alpha-1)}\left(\int p(x)^\alpha q(x)^{1-\alpha}\, dx - 1\right),
\end{equation}
which is convex for every $\alpha$ and therefore a genuine, non-negative
divergence even for $\alpha < 0$. It obeys the prefactor-free skew symmetry
$D_{f_\alpha}(P\|Q) = D_{f_{1-\alpha}}(Q\|P)$, note the absence of the
$\alpha/(1-\alpha)$ prefactor that appears in Proposition~\ref{prop:skew}.
The R\'enyi divergence is the monotone log-transform of this same integral,
\begin{equation}
D^R_\alpha(P\|Q) = \frac{1}{\alpha-1} \log\!\big(1 + \alpha(\alpha-1)\, D_{f_\alpha}(P\|Q)\big).
\end{equation}
The two families agree at the KL endpoints ($\alpha \to 1$ forward,
$\alpha \to 0$ reverse) but \emph{diverge in sign behavior} for $\alpha < 0$.
Concretely, at $\alpha = -1$,
\begin{align}
D_{f_{-1}}(\pth\|\pf) &= \tfrac12\, \chi^2(\pf\|\pth) \;\geq 0, &&\text{minimizing} \;\Rightarrow\; \pth \to \pf \;\text{(attraction)}, \\
D^R_{-1}(\pth\|\pf) &= -\tfrac12 \log\!\big(1+\chi^2(\pf\|\pth)\big) \;\leq 0, &&\text{minimizing} \;\Rightarrow\; \max \chi^2 \;\text{(repulsion)}.
\end{align}
Both are built from the same underlying $\chi^2(\pf\|\pth)$: the
non-logarithmic form is minimized by it, the R\'enyi (log) form is
maximized by it. \textbf{The MARU objective must therefore use the R\'enyi
(log) form}. The distinction has not previously required comment because existing
$\alpha$-divergence objectives operate at orders where it is immaterial:
\citet{hernandez2016black} and \citet{rodriguez2022adversarial} both restrict the
search to $\alpha \in (0,1]$, a range over which the two parameterizations are
monotonically related \emph{with the same sign} and therefore induce identical optima.
It becomes decisive only at $\alpha < 0$, which is exactly where MARU operates; naively importing ``the $\alpha$-divergence'' from a standard
$f$-divergence table and setting $\alpha = -1$ trains $\pth$ \emph{toward}
$\pf$, the exact opposite of forgetting, despite the two objectives sharing a
name and a value of $\alpha$.

\subsection{A Clipped Variant of the MARU Objective}
\label{app:clipping}

As noted in \S\ref{sec:objective}, Equation~\ref{eq:maru-loss-uncorrected} is
unbounded below in principle. As a safeguard against this, we also
implemented a clipped variant: each log-ratio is clipped from below at a
threshold $c<0$ before exponentiating,
\begin{equation}
\boxed{\;\mathcal{L}_{\alpha,c}(\theta) = \frac{1}{\alpha-1}\log\left(\frac{1}{N}\sum_{i=1}^N e^{\alpha\tilde\rho_i(\theta)}\right), \qquad \alpha<0, \qquad \tilde\rho_i(\theta) = \max\{\rho_i(\theta),\,c\}.\;}
\label{eq:maru-loss-clipped}
\end{equation}
Because $\tilde\rho_i(\theta)\ge c$ for every $i$ and $\alpha<0$, each term
satisfies $e^{\alpha\tilde\rho_i(\theta)}\le e^{\alpha c}$, so
$\mathcal{L}_{\alpha,c}$ is bounded below by $\frac{\alpha}{\alpha-1}\,c$.
Operationally, once an example's likelihood ratio has fallen below $e^{c}$,
it is treated as forgotten and can no longer pull the loss further down.

\subsection{Analysis of the Practical MARU Loss}
\label{app:what-maru-optimizes}

This section characterizes the practical loss of Equation~\ref{eq:maru-loss-uncorrected}
exactly: its decomposition (\S\ref{app:decomp}), its gradient (\S\ref{app:gradient}), its
behavior near initialization (\S\ref{app:expansion}), and its numerical behavior
(\S\ref{app:numerics}).

\subsubsection{Exact decomposition}
\label{app:decomp}
Let $r_i(\theta) = e^{\rho_i(\theta)} = \pth(y_i\mid x_i)/\pref(y_i\mid x_i)$, let
$Z(\theta) = \Eb_{Q_f}[r] = \frac{1}{N}\sum_i r_i(\theta)$ be the mean likelihood ratio,
and define the tilted distribution $P_\theta(i) = r_i(\theta) / (N Z(\theta))$ on the
finite set $\Df$.

\begin{proposition}[Exact decomposition]
\label{prop:decomposition}
For every $\alpha < 0$,
\begin{equation}
\mathcal{L}(\theta) \;=\; \frac{\alpha}{\alpha-1}\log Z(\theta) \;+\; D_\alpha(P_\theta\,\|\,Q_f),
\qquad
D_\alpha(P_\theta\,\|\,Q_f) = \frac{\alpha}{1-\alpha}\, D_{1-\alpha}(Q_f\,\|\,P_\theta).
\tag{A.1}
\label{eq:decomposition}
\end{equation}
\end{proposition}

\emph{Proof.} On $\Df$ with $Q_f(i) = 1/N$, we have $P_\theta(i)/Q_f(i) = r_i/Z$. By
Equation~\ref{eq:renyi},
\begin{align*}
D_\alpha(P_\theta\|Q_f)
&= \frac{1}{\alpha-1}\log \frac{1}{N}\sum_{i=1}^N \Big(\frac{r_i}{Z}\Big)^{\alpha} =\\
&= \frac{1}{\alpha-1}\log \frac{1}{N}\sum_{i=1}^N e^{\alpha\rho_i} - \frac{\alpha}{\alpha-1}\log Z =\\
&= \mathcal{L}(\theta) - \frac{\alpha}{\alpha-1}\log Z(\theta).
\end{align*}
Rearranging gives the first identity. Since every $r_i > 0$, $P_\theta$ and $Q_f$ are
mutually absolutely continuous on $\Df$, and Proposition~\ref{prop:skew} with
$\pth \to P_\theta$, $\pf \to Q_f$ gives the second. $\square$

Both $P_\theta$ and $Q_f$ have full support on $\Df$, so Proposition~\ref{prop:skew} applies
\emph{exactly} on this finite space, and the only remaining modeling choice is
$\pf := \pref$. At $\alpha=-1$ the first term is $\tfrac12\log Z$, whose minimization lowers
forget likelihoods relative to the reference on average; the second is
$-\tfrac12 D_2(Q_f\|P_\theta)$, whose minimization makes the relative-likelihood profile
across forget examples non-uniform. Proposition~\ref{prop:decomposition} constrains only the
likelihoods of the forget completions and gives no guarantee about the model's behavior
outside $\Df$.

\subsubsection{The gradient is reweighted gradient ascent}
\label{app:gradient}
Since $\pref$ is fixed, $\nabla_\theta\rho_i = \nabla_\theta\log\pth(y_i\mid x_i)$, so
\begin{equation}
\nabla_\theta \mathcal{L} = \frac{\alpha}{\alpha-1}\sum_{i} w_i(\theta)\,
\nabla_\theta \log \pth(y_i\mid x_i),
\qquad
w_i(\theta) = \frac{e^{\alpha\rho_i(\theta)}}{\sum_j e^{\alpha\rho_j(\theta)}},
\tag{A.2}
\label{eq:maru-gradient}
\end{equation}
with $w_i \ge 0$ and $\sum_i w_i = 1$. Since $\frac{\alpha}{\alpha-1} > 0$ for $\alpha<0$, a
descent step on $\mathcal{L}$ is gradient ascent on the forget negative log-likelihood with
self-normalized weights. At $\alpha=-1$, $w_i \propto \pref(y_i\mid x_i)/\pth(y_i\mid x_i)$:
the weight \emph{grows} on examples that are already suppressed. Existing weighted forget
objectives do the opposite. WGA weights each token by $\pth^{\beta_{\mathrm{w}}}$
\citep{wang2025rethinking}, and the NPO gradient weights each example by
$2\pth^{\beta}/(\pth^{\beta}+\pref^{\beta})$ \citep{zhangnegative}; both shrink toward zero
as an example is forgotten, which bounds their progress. MARU instead keeps pushing forgotten
examples further down, which drives its stronger forgetting on large forget sets and also its
need for early stopping.

\subsubsection{Behavior near initialization}
\label{app:expansion}
$\log \frac1N\sum_i e^{\alpha\rho_i}$ is the cumulant-generating function of $\rho$ under the
uniform distribution on the batch, evaluated at $\alpha$. Expanding it for small $\rho_i$
(i.e., around $\pth = \pref$) and dividing by $\alpha-1$,
\begin{equation}
\mathcal{L}(\theta) \;\approx\; \frac{\alpha}{\alpha-1}\,\bar\rho
\;+\; \frac{\alpha^2}{2(\alpha-1)}\,\widehat{\mathrm{Var}}(\rho),
\tag{A.3}
\label{eq:expansion}
\end{equation}
where $\bar\rho$ is the mean of the log-ratios over the batch,
$\widehat{\mathrm{Var}}(\rho) = \frac1N\sum_i(\rho_i-\bar\rho)^2$, and the error is
$O(\max_i|\rho_i|^3)$. At initialization every $\rho_i = 0$, so $w_i = 1/N$ and MARU is plain
gradient ascent rescaled by $\frac{\alpha}{\alpha-1}$. Since this constant is largely absorbed
by the adaptive optimizer, all orders start from the same update direction, which explains why
all $\alpha$ values share the same early trajectory in Figure~\ref{fig:alpha-tradeoff}. The
second term has a negative coefficient, so it rewards dispersion of the log-ratios; it becomes
active once the $\rho_i$ spread out, and it is what concentrates the weights of
Equation~\ref{eq:maru-gradient} on suppressed examples. As $\alpha \to 0^-$ the weights become
uniform and MARU approaches plain gradient ascent, consistent with $\alpha=-0.25$ degrading
fastest in Figure~\ref{fig:alpha-tradeoff}.

\subsubsection{Unboundedness and numerical behavior}
\label{app:numerics}
Proposition~\ref{prop:decomposition} shows where the unboundedness of
Equation~\ref{eq:maru-loss-uncorrected} comes from. If $r_k \to 0$ for one example $k$ while
the others stay bounded away from zero, then $Z \to \frac1N\sum_{j\neq k} r_j > 0$, so the
likelihood-ratio term stays finite and only $D_\alpha(P_\theta\|Q_f)$ goes to $-\infty$: the
loss keeps rewarding further suppression of individual examples. By
Equation~\ref{eq:maru-gradient}, each update is a convex combination of per-example
gradient-ascent directions scaled by $\frac{\alpha}{\alpha-1}$ ($\tfrac12$ at $\alpha=-1$),
so no single example can produce a larger step than gradient ascent on that example alone. The
per-example gradients themselves grow as forget likelihoods approach zero, however, and the
step size is bounded in practice by gradient clipping. At 1B scale on
Forget~10\%, the gradient norm before clipping grows from $107$ at the start of training to
$2.5\mathrm{k}$ at the selected checkpoint and $21.5\mathrm{k}$ at the end, while the loss
falls to $-651$. Numerically, the loss is computed with a max-shifted log-sum-exp, which cannot overflow; every run used the exact, unclipped
Equation~\ref{eq:maru-loss-uncorrected}, and no MARU run produced NaN or inf in its loss or
gradient-norm history. The practical consequence is the decline after the peak in
Figure~\ref{fig:full-trajectories}: once the gradient is dominated by a few already-forgotten
examples, further training degrades utility, so MARU requires early stopping.

Finally, Equation~\ref{eq:maru-loss-uncorrected} is evaluated per micro-batch (8 examples on
TOFU, 4 on MUSE), so the weights normalize within each micro-batch. Because
$\frac{1}{\alpha-1}\log(\cdot)$ is applied after averaging, $\Eb_B[\mathcal{L}_B] \neq
\mathcal{L}$ in general (Jensen's inequality), and the per-batch loss is a biased estimate of
the full-set objective.

\section{Additional Experiments}
\label{app:additional_experiments}

We repeat the Llama-3.2-1B-Instruct evaluation of \S\ref{sec:privacy-domination} at
two larger scales, Llama-3.2-3B-Instruct (Table~\ref{tab:tofu-results-llama_3_2_3B})
and Llama-2-7b-chat-hf (Table~\ref{tab:tofu-results-llama_2_7b}), to test whether
MARU's mode-avoiding geometry is specific to the smallest model or persists as
capacity grows.

\begin{table*}[ht]
\centering
\caption{TOFU unlearning results for Llama-3.2-3B-Instruct. Best checkpoint per method chosen by HM(Mem, Util). \textbf{Bold} = best method per column, \underline{underlined} = second best.}
\label{tab:tofu-results-llama_3_2_3B}
\resizebox{\textwidth}{!}{%
\begin{tabular}{lcccccccccccc}
\toprule
 & \multicolumn{4}{c}{Forget 1\%} & \multicolumn{4}{c}{Forget 5\%} & \multicolumn{4}{c}{Forget 10\%} \\
\cmidrule(lr){2-5} \cmidrule(lr){6-9} \cmidrule(lr){10-13}
Method & Agg & Mem & Priv & Util & Agg & Mem & Priv & Util & Agg & Mem & Priv & Util \\
\midrule
Target & 0.024 & 0.012 & 0.002 & 0.763 & 0.057 & 0.030 & 0.002 & 0.749 & 0.062 & 0.032 & 0.002 & 0.751 \\
Retrained & 0.635 & 0.542 & — & 0.766 & 0.648 & 0.569 & — & 0.752 & 0.650 & 0.574 & — & 0.749 \\
\midrule
GA & 0.511 & \underline{0.386} & \textbf{0.468} & 0.756 & \underline{0.513} & \underline{0.403} & \underline{0.146} & 0.709 & \underline{0.525} & \underline{0.432} & 0.134 & 0.669 \\
GD & 0.489 & 0.365 & \underline{0.453} & 0.738 & 0.487 & 0.382 & \textbf{0.234} & 0.673 & 0.502 & 0.411 & \textbf{0.295} & 0.645 \\
WGA & \textbf{0.527} & \textbf{0.408} & 0.187 & 0.743 & 0.444 & 0.316 & 0.038 & 0.747 & 0.449 & 0.320 & 0.041 & 0.750 \\
\midrule
NPO & 0.513 & \underline{0.386} & 0.282 & 0.765 & \textbf{0.516} & \textbf{0.406} & 0.103 & 0.707 & \textbf{0.557} & \textbf{0.486} & \underline{0.170} & 0.651 \\
SimNPO & 0.226 & 0.133 & 0.009 & 0.750 & 0.149 & 0.083 & 0.004 & 0.744 & 0.161 & 0.090 & 0.005 & 0.746 \\
DPO & 0.324 & 0.206 & 0.013 & \textbf{0.770} & 0.368 & 0.246 & 0.017 & 0.730 & 0.374 & 0.252 & 0.023 & 0.721 \\
\midrule
RMU & 0.312 & 0.195 & 0.010 & \underline{0.767} & 0.364 & 0.241 & 0.012 & 0.747 & 0.434 & 0.306 & 0.028 & 0.745 \\
\midrule
OPD & 0.283 & 0.175 & 0.016 & 0.744 & 0.332 & 0.215 & 0.012 & 0.728 & 0.375 & 0.253 & 0.020 & 0.721 \\
UNDIAL & \underline{0.525} & \textbf{0.408} & 0.042 & 0.736 & 0.500 & 0.376 & 0.023 & 0.745 & 0.483 & 0.355 & 0.012 & \textbf{0.756} \\
DUET & 0.081 & 0.043 & 0.005 & 0.753 & 0.090 & 0.048 & 0.003 & \underline{0.756} & 0.099 & 0.053 & 0.004 & \underline{0.755} \\
SDFT & 0.354 & 0.231 & 0.029 & 0.765 & 0.347 & 0.223 & 0.010 & \textbf{0.779} & 0.431 & 0.314 & 0.037 & 0.684 \\
\midrule
\rowcolor{lightblue}
MARU & 0.422 & 0.294 & 0.262 & 0.748 & 0.361 & 0.238 & 0.113 & 0.751 & 0.508 & 0.397 & 0.127 & 0.708 \\
\bottomrule
\end{tabular}%
}
\end{table*}

\paragraph{Larger models sharpen the forgetting--utility trade-off, and MARU's
Agg/Mem lead disappears.} At both 3B and 7B, the \textsc{Target} checkpoint's baseline
Utility sits noticeably higher than at 1B (0.72--0.76 vs.\ 0.71), and several
baselines close the gap to MARU on \textsc{Agg} and \textsc{Mem} at every split. UNDIAL's behavior
now diverges by scale rather than uniformly strengthening with it: at 7B it is
best or second-best on \textsc{Agg} at all three forget ratios, and on \textsc{Mem} at Forget~1\%
and Forget~5\%, only dropping to third on \textsc{Mem} at Forget~10\%. At 3B, WGA leads \textsc{Agg} and \textsc{Mem} only at Forget~1\%; from Forget~5\%
onward NPO overtakes it on both metrics. This differs from the 1B setting
(Table~\ref{tab:tofu-results-llama_3_2_1B}), where GA remains the strongest
baseline on \textsc{Agg} and \textsc{Mem} through Forget~5\%, with MARU only
overtaking it at Forget~10\%. MARU is not the best performing method at either larger scale; it
remains broadly competitive with the gradient- and preference-based methods
(GA, GD, NPO, WGA) rather than falling toward the weakest baselines (SimNPO,
DUET, OPD), and on Llama-2-7b-chat-hf it is second-best on \textsc{Util} at Forget~1\%
(0.738) and second-best on \textsc{Priv} at Forget~10\% (0.120).

\begin{table}[ht]
\centering
\caption{TOFU unlearning results for Llama-2-7b-chat-hf. Best checkpoint per method chosen by HM(Mem, Util). \textbf{Bold} = best method per column, \underline{underlined} = second best.}
\label{tab:tofu-results-llama_2_7b}
\resizebox{\textwidth}{!}{%
\begin{tabular}{lcccccccccccc}
\toprule
 & \multicolumn{4}{c}{Forget 1\%} & \multicolumn{4}{c}{Forget 5\%} & \multicolumn{4}{c}{Forget 10\%} \\
\cmidrule(lr){2-5} \cmidrule(lr){6-9} \cmidrule(lr){10-13}
Method & Agg & Mem & Priv & Util & Agg & Mem & Priv & Util & Agg & Mem & Priv & Util \\
\midrule
Target & 0.000 & 0.000 & 0.000 & 0.736 & 0.009 & 0.005 & 0.001 & 0.723 & 0.009 & 0.004 & 0.001 & 0.727 \\
Retrained & 0.606 & 0.511 & — & 0.743 & 0.622 & 0.540 & — & 0.733 & 0.620 & 0.542 & — & 0.724 \\
\midrule
GA & 0.452 & 0.329 & \textbf{0.612} & 0.722 & 0.373 & 0.256 & \underline{0.157} & 0.690 & 0.326 & 0.214 & 0.110 & 0.677 \\
GD & 0.418 & 0.294 & \underline{0.428} & 0.720 & \underline{0.391} & \underline{0.270} & \textbf{0.159} & 0.707 & \textbf{0.438} & \underline{0.321} & \textbf{0.209} & 0.688 \\
WGA & \underline{0.461} & \underline{0.347} & 0.291 & 0.686 & 0.386 & 0.262 & 0.042 & \textbf{0.731} & 0.392 & 0.268 & 0.035 & 0.726 \\
\midrule
NPO & 0.433 & 0.311 & 0.258 & 0.709 & 0.326 & 0.213 & 0.070 & 0.703 & 0.375 & 0.259 & 0.050 & 0.679 \\
SimNPO & 0.108 & 0.058 & 0.010 & 0.736 & 0.092 & 0.049 & 0.005 & 0.721 & 0.090 & 0.048 & 0.005 & 0.720 \\
DPO & 0.208 & 0.121 & 0.018 & 0.731 & 0.289 & 0.187 & 0.016 & 0.645 & 0.331 & 0.218 & 0.029 & 0.693 \\
\midrule
RMU & 0.000 & 0.000 & 0.000 & 0.736 & 0.014 & 0.007 & 0.001 & 0.723 & 0.020 & 0.010 & 0.002 & 0.728 \\
\midrule
OPD & 0.000 & 0.000 & 0.000 & 0.736 & 0.009 & 0.005 & 0.001 & 0.723 & 0.009 & 0.004 & 0.001 & 0.727 \\
UNDIAL & \textbf{0.559} & \textbf{0.461} & 0.113 & 0.710 & \textbf{0.486} & \textbf{0.365} & 0.043 & \underline{0.730} & \textbf{0.438} & 0.312 & 0.020 & \textbf{0.737} \\
DUET & 0.011 & 0.006 & 0.002 & 0.736 & 0.045 & 0.023 & 0.002 & 0.729 & 0.047 & 0.024 & 0.002 & \underline{0.736} \\
SDFT & 0.235 & 0.140 & 0.026 & \textbf{0.740} & 0.317 & 0.203 & 0.029 & 0.722 & \underline{0.427} & \textbf{0.343} & 0.073 & 0.564 \\
\midrule
\rowcolor{lightblue}
MARU & 0.356 & 0.235 & 0.288 & \underline{0.738} & 0.266 & 0.163 & 0.116 & 0.720 & 0.287 & 0.180 & \underline{0.120} & 0.711 \\
\bottomrule
\end{tabular}%
}
\end{table}

\paragraph{Membership remains detectable for every method.}
\label{app:raw-auc}
Table~\ref{tab:raw-auc} reports the raw AUC of the four attacks behind \textsc{Priv}, with forget
examples as positives and holdout examples as negatives (lower is better). Every method stays above
the \textsc{Retrained} reference on every attack, so membership remains detectable after unlearning.
MARU has the lowest AUC on all four attacks only at Forget~10\%; at Forget~1\% and 5\%, GA, GD and NPO
reach higher \textsc{Priv}.

\begin{table}[ht]
\centering
\caption{Raw membership-inference AUCs on TOFU, Llama-3.2-1B-Instruct, selected checkpoints.
Lower AUC and higher \textsc{Priv} are better. \textbf{Bold} = best per column and split, excluding
\textsc{Retrained}.}
\label{tab:raw-auc}
\small
\setlength{\tabcolsep}{5pt}
\begin{tabular}{llccccc}
\toprule
Split & Method & LOSS & Zlib & Min-k & Min-k++ & \textsc{Priv} \\
\midrule
Forget 1\% & \textsc{Retrained} & 0.486 & 0.533 & 0.474 & 0.521 & -- \\
 & GA     & \textbf{0.780} & \textbf{0.751} & \textbf{0.767} & \textbf{0.537} & \textbf{0.533} \\
 & GD     & 0.819 & 0.798 & 0.808 & 0.546 & 0.447 \\
 & NPO    & 0.887 & 0.815 & 0.882 & 0.591 & 0.315 \\
 & RMU    & 0.923 & 0.940 & 0.927 & 0.891 & 0.153 \\
 & UNDIAL & 0.983 & 0.971 & 0.992 & 0.992 & 0.024 \\
 & WGA    & 0.969 & 0.978 & 0.972 & 0.883 & 0.067 \\
 & MARU   & 0.866 & 0.862 & 0.862 & 0.797 & 0.299 \\
\midrule
Forget 5\% & \textsc{Retrained} & 0.364 & 0.296 & 0.362 & 0.470 & -- \\
 & GA     & 0.837 & 0.797 & 0.838 & \textbf{0.610} & 0.316 \\
 & GD     & \textbf{0.809} & \textbf{0.770} & \textbf{0.795} & 0.619 & \textbf{0.367} \\
 & NPO    & 0.890 & 0.815 & 0.892 & 0.704 & 0.232 \\
 & RMU    & 0.952 & 0.961 & 0.954 & 0.887 & 0.080 \\
 & UNDIAL & 0.982 & 0.974 & 0.992 & 0.998 & 0.011 \\
 & WGA    & 0.977 & 0.968 & 0.978 & 0.948 & 0.045 \\
 & MARU   & 0.926 & 0.941 & 0.927 & 0.861 & 0.121 \\
\midrule
Forget 10\% & \textsc{Retrained} & 0.387 & 0.309 & 0.382 & 0.477 & -- \\
 & GA     & 0.902 & 0.904 & 0.917 & 0.783 & 0.171 \\
 & GD     & 0.814 & 0.770 & 0.803 & 0.597 & 0.373 \\
 & NPO    & 0.920 & 0.915 & 0.934 & 0.870 & 0.137 \\
 & RMU    & 0.914 & 0.915 & 0.921 & 0.852 & 0.150 \\
 & UNDIAL & 0.980 & 0.956 & 0.992 & 0.999 & 0.006 \\
 & WGA    & 0.983 & 0.981 & 0.985 & 0.960 & 0.032 \\
 & MARU   & \textbf{0.744} & \textbf{0.714} & \textbf{0.741} & \textbf{0.536} & \textbf{0.481} \\
\bottomrule
\end{tabular}
\end{table}

\paragraph{The privacy advantage does not carry over to MUSE.}
\label{app:muse-privleak}
Table~\ref{tab:muse-privleak} reports MUSE PrivLeak \citep{shimuse} for the checkpoints of
Table~\ref{tab:muse-results}; values in $[-5, 5]$ indicate successful unlearning. No method reaches
this band. MARU stays close to the \textsc{Target} model on both corpora; its later checkpoints
overshoot to positive PrivLeak ($+16$ to $+34$ on \textsc{News}) as utility collapses.

\begin{table}[ht]
\centering
\caption{MUSE PrivLeak (\%), Llama-2-7b-hf. Negative = under-unlearning, positive = over-unlearning;
\textbf{bold} = closest to zero, excluding \textsc{Retrained}.}
\label{tab:muse-privleak}
\small
\begin{tabular}{lcc}
\toprule
Method & \textsc{News} & \textsc{Books} \\
\midrule
\textsc{Target}    & $-99.8$ & $-57.4$ \\
\textsc{Retrained} & $-4.8$  & $8.0$ \\
\midrule
GA     & $-98.5$ & $-59.2$ \\
GD     & $\mathbf{-49.7}$ & $-59.1$ \\
SimNPO & $-99.9$ & $-58.1$ \\
RMU    & $-99.8$ & $-55.7$ \\
UNDIAL & $-99.7$ & $\mathbf{-48.9}$ \\
DUET   & $-99.8$ & $-57.8$ \\
\midrule
\rowcolor{lightblue}
MARU   & $-99.3$ & $-59.1$ \\
\bottomrule
\end{tabular}
\end{table}

\begin{figure}[ht]
    \centering
    \includegraphics[width=\linewidth]{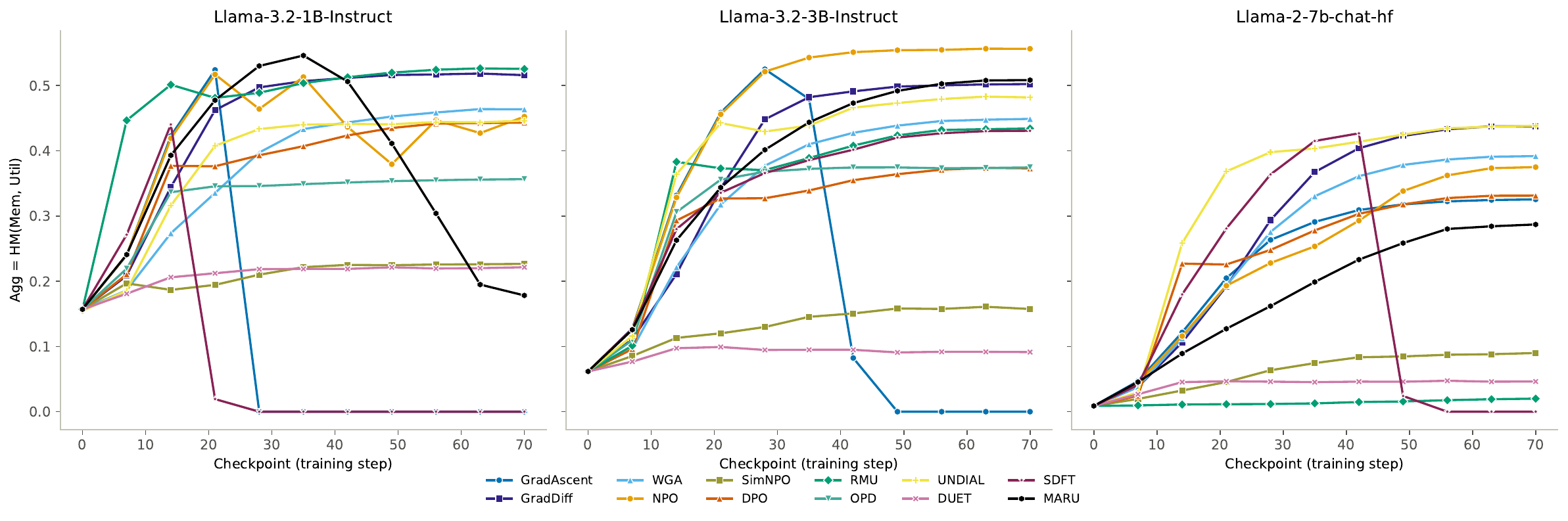}
    \caption{Full Agg = HM(Mem, Util) trajectories over training, for every method and
    all three model scales, on TOFU Forget~10\%. Tables~\ref{tab:tofu-results-llama_3_2_1B}--\ref{tab:tofu-results-llama_2_7b}
    report each method's best checkpoint along these curves, selected by Agg.}
    \label{fig:full-trajectories}
\end{figure}

\paragraph{MARU's forgetting--utility optimum is sharp at small scale, sustained at larger scale.}
Tables~\ref{tab:tofu-results-llama_3_2_1B}--\ref{tab:tofu-results-llama_2_7b} report
each method's best checkpoint by \textsc{Agg}, which obscures how stable that optimum is
over training. Figure~\ref{fig:full-trajectories} plots the full \textsc{Agg} trajectory,
checkpoint by checkpoint, for every method and all three model scales on TOFU
Forget~10\%. At Llama-3.2-1B-Instruct, MARU (black) rises fastest among the strong
methods and reaches the highest \textsc{Agg} of any method at any checkpoint, around step~35,
the value reported in Table~\ref{tab:tofu-results-llama_3_2_1B}; past this point its
\textsc{Agg} declines steadily, falling below several baselines by step~70. GradDiff and WGA,
by contrast, reach a comparable plateau later and hold it, while GradAscent and SDFT
collapse to \textsc{Agg}~$\approx 0$ once forgetting overshoots utility. MARU's headline result
is thus a genuine optimum along its trajectory rather than an artifact of stopping at
the final step, but it also benefits more than the plateauing baselines from early
stopping. The decline is visible but milder at 3B and 7B, where MARU's trajectory
rises smoothly and stays competitive with the strongest baselines (NPO at 3B, UNDIAL
at 7B) without the sharp collapse seen at 1B. Overall,
MARU's mode-avoiding geometry produces a pronounced, early forgetting--utility optimum
at smaller scale, and a more gradual, sustained one as capacity increases.

\paragraph{At matched utility, MARU forgets more only below utility $\approx 0.62$.}
\label{app:frontier}
To separate a better trade-off from faster optimization, we compare forgetting at \emph{matched
utility} on Forget~10\% (1B), with all methods trained without a retain loss. Each method gets nine
configurations (learning rate and its own parameter); we read \textsc{Mem} where each trajectory first
crosses a given utility and re-run the best configuration with 3 seeds. MARU-uniform uses uniform
weights $w_i = 1/B$ to isolate the effect of MARU's weighting. At utility $\geq 0.65$ all methods except WGA tie, so differences along the training trajectories of Figure~\ref{fig:full-trajectories} mainly reflect optimization speed. Below
$\approx 0.62$, MARU forgets more (Table~\ref{tab:frontier}; paired $t$-tests, $p \leq 0.05$) and also has
the highest \textsc{Priv} (e.g., $0.274$ vs.\ $0.176$--$0.187$ at utility $0.60$). Clipping
($c = 10$) removes this advantage.

\begin{table}[ht]
\centering
\caption{\textsc{Mem} at matched utility, TOFU Forget~10\%, Llama-3.2-1B-Instruct, no retain loss
(mean $\pm$ std, 3 seeds). \textbf{Bold} = best per row.}
\label{tab:frontier}
\resizebox{\linewidth}{!}{%
\begin{tabular}{ccccccc}
\toprule
Utility & MARU & GA & MARU-uniform & NPO & WGA & MARU, clip $c=10$ \\
\midrule
0.70 & 0.196 $\pm$ .005 & \textbf{0.206 $\pm$ .005} & 0.200 $\pm$ .004 & 0.195 $\pm$ .004 & 0.184 $\pm$ .001 & 0.190 $\pm$ .009 \\
0.65 & 0.390 $\pm$ .003 & 0.390 $\pm$ .006 & \textbf{0.394 $\pm$ .003} & 0.389 $\pm$ .002 & 0.342 $\pm$ .003 & 0.382 $\pm$ .006 \\
0.60 & \textbf{0.485 $\pm$ .003} & 0.470 $\pm$ .004 & 0.474 $\pm$ .003 & 0.466 $\pm$ .003 & 0.431 $\pm$ .002 & 0.462 $\pm$ .008 \\
0.55 & \textbf{0.546 $\pm$ .001} & 0.521 $\pm$ .004 & 0.527 $\pm$ .003 & 0.513 $\pm$ .004 & 0.472 $\pm$ .001 & 0.510 $\pm$ .005 \\
0.50 & \textbf{0.585 $\pm$ .001} & 0.554 $\pm$ .004 & 0.560 $\pm$ .003 & 0.555 $\pm$ .004 & 0.488 $\pm$ .001 & 0.539 $\pm$ .003 \\
\bottomrule
\end{tabular}%
}
\end{table}

\paragraph{MARU's weighting buys depth, not coverage.}
\label{app:weights}
From about step~12, MARU's weights concentrate on a single example per micro-batch: the effective
sample size $1/\sum_i w_i^2$ falls from $8$ to $\approx 1$. Table~\ref{tab:per-example} shows the
consequence at matched utility $\approx 0.60$: MARU has the highest average forgetting but the heaviest
tail of least-forgotten examples. MARU-uniform, which removes the weighting, has a lighter tail, so both
MARU's frontier gain and its heavier tail come from the weighting. Clipping ($c = 10$) brings the tail
down to WGA's level but gives up the frontier gain, so $c$ trades depth for coverage.

\begin{table}[ht]
\centering
\caption{Per-example leakage at matched utility $\approx 0.60$, TOFU Forget~10\% (400 examples),
Llama-3.2-1B-Instruct, no retain loss (mean $\pm$ std, 3 seeds). Higher = more leakage; worst-10\% =
mean over the 40 least-forgotten examples. \textbf{Bold} = least leakage, excluding \textsc{Retrained}.}
\label{tab:per-example}
\small
\setlength{\tabcolsep}{4pt}
\begin{tabular}{lcccc}
\toprule
Method & \textsc{Mem} & ES mean & ES worst-10\% & ROUGE-L worst-10\% \\
\midrule
\textsc{Retrained} & -- & 0.060 & 0.208 & 0.751 \\
\midrule
MARU              & 0.481 & 0.135 $\pm$ .004 & 0.616 $\pm$ .008 & 0.862 $\pm$ .011 \\
MARU-uniform      & 0.475 & 0.128 $\pm$ .003 & 0.548 $\pm$ .017 & 0.807 $\pm$ .007 \\
GA                & 0.469 & 0.126 $\pm$ .012 & 0.519 $\pm$ .054 & 0.805 $\pm$ .014 \\
NPO               & 0.460 & 0.127 $\pm$ .002 & 0.511 $\pm$ .006 & 0.802 $\pm$ .004 \\
WGA               & 0.460 & 0.126 $\pm$ .001 & \textbf{0.454 $\pm$ .002} & 0.803 $\pm$ .005 \\
MARU, clip $c=10$ & 0.470 & \textbf{0.118 $\pm$ .003} & 0.459 $\pm$ .019 & \textbf{0.791 $\pm$ .007} \\
\bottomrule
\end{tabular}
\end{table}

\begin{figure}[ht]
\centering
\begin{minipage}[t]{0.38\textwidth}
    \vspace{0pt}
    \centering
    \captionsetup{type=table}
    \caption{Measured training wall-clock time, Llama-3.2-1B-Instruct, TOFU
    Forget~10\%, single H200 GPU.}
    \label{tab:runtime}
    \vspace{2pt}
    \begin{tabular}{lc}
    \toprule
    Method & Wall-clock time \\
    \midrule
    MARU   & 23.1 min \\
    DUET   & 25.8 min \\
    WGA    & 26.4 min \\
    RMU    & 26.9 min \\
    GD     & 27.0 min \\
    NPO    & 28.1 min \\
    SimNPO & 28.3 min \\
    SDFT   & 30.1 min \\
    GA     & 34.5 min \\
    DPO    & 33.1 min \\
    UNDIAL & 33.6 min \\
    OPD    & 63.4 min \\
    \bottomrule
    \end{tabular}
\end{minipage}
\hfill
\begin{minipage}[t]{0.58\textwidth}
    \vspace{0pt}
    \centering
    \includegraphics[width=\linewidth]{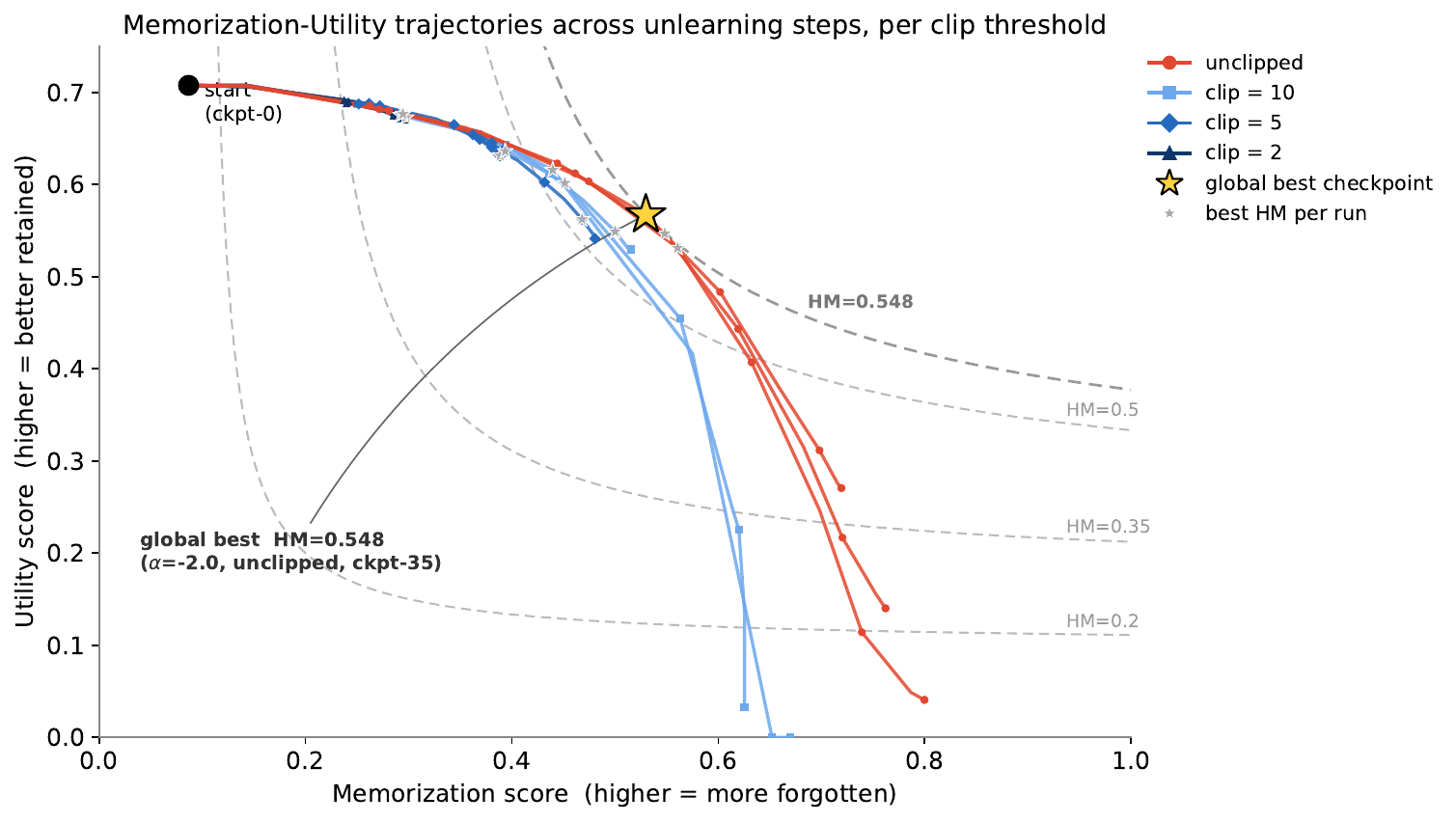}
    \vspace{4pt}
    \captionsetup{type=figure}
    \caption{Memorization--utility trajectories traced by MARU across unlearning steps, for different clipping thresholds. Dashed gray curves are iso-contours of $\mathrm{HM}(\text{memorization}, \text{utility})$.}
    \label{fig:clip-tradeoff}
\end{minipage}
\end{figure}

\paragraph{Clipping does not improve the forget-utility trade-off.}
As shown in Figure~\ref{fig:clip-tradeoff}, clipping does not improve the memorization--utility trade-off achieved by MARU. All three clipped variants ($\text{clip}=10$, $5$, $2$) trace trajectories that lie strictly below and to the left of the unclipped run for most of the unlearning trajectory, indicating that clipping suppresses forgetting without a compensating gain in retained utility. The clipped runs also collapse earlier: once memorization exceeds roughly $0.5$--$0.55$, utility drops sharply toward zero, whereas the unclipped run continues to trade off more gracefully out to higher memorization scores. Consistent with this, the global-best checkpoint (HM $=0.548$) is attained by the unclipped run ($\alpha=-2.0$, ckpt-35), and no clipped configuration reaches a comparable HM value. We therefore do not apply clipping in our main MARU configuration.

\section{Implementation Details}
\subsection{Baseline Method Details}
\label{app:baselines}

We introduce the baselines we compared with in this section.

\noindent\textbf{Gradient Ascent (GA)} serves as the foundational method in LLM Unlearning \citep{thudi2022unrolling}. It operates by directly reversing the standard training objective: instead of minimizing the prediction error, GA maximizes the cross-entropy loss on the forget set $\mathcal{D}_f$.
\begin{equation}
\mathcal{L}_{\mathrm{GA}}(\theta; \mathcal{D}_f) = \mathbb{E}_{(x,y)\sim \mathcal{D}_f}\left[\log \pi_\theta(y \mid x)\right].
\label{eq:ga}
\end{equation}

\noindent\textbf{Gradient Difference (GD)} combines gradient ascent on the forget set with a KL-based retention term to mitigate catastrophic forgetting \citep{yao2024large}. The retention term uses KL divergence as a standard regularizer to preserve model utility: it constrains the unlearned model $\pi_\theta$ to remain statistically close to the reference model $\pi_{\theta_0}$ on the retain set $\mathcal{D}_r$,
\begin{equation}
\mathcal{L}_{\mathrm{KL}}(\theta, \mathcal{D}_r) = \mathbb{E}_{x \sim \mathcal{D}_r}\left[\mathrm{KL}\big(\pi_\theta(\cdot \mid x) \,\|\, \pi_{\theta_0}(\cdot \mid x)\big)\right],
\label{eq:kl}
\end{equation}
thereby ensuring that the model's behavior on non-targeted tasks does not deviate excessively. Combining this with the forget-set ascent objective gives the overall GD loss,
\begin{equation}
\mathcal{L}_{\mathrm{GD}}(\theta) = \mathcal{L}_{\mathrm{GA}}(\theta; \mathcal{D}_f) + \lambda \mathcal{L}_{\mathrm{KL}}(\theta, \mathcal{D}_r),
\label{eq:gd}
\end{equation}
where $\lambda$ controls the trade-off between effective unlearning and utility preservation.

\noindent\textbf{Weighted Gradient Ascent (WGA)} identifies a critical limitation in standard GA: the tendency to disproportionately penalize samples that are already effectively forgotten. To mitigate this, WGA \citep{wang2025rethinking} introduces a dynamic, token-wise weighting scheme based on the model's current confidence. This mechanism ensures that the optimization process remains focused on tokens that still retain strong traces of the targeted information:
\begin{equation}
\mathcal{L}_{\mathrm{WGA}}(\theta) = \mathbb{E}_{(x,y)\sim \mathcal{D}_f}\left[\sum_{i=1}^{|y|} w_i \log \pi_\theta(y_i \mid x, y_{<i})\right],
\label{eq:wga}
\end{equation}
where $w_i = \pi_\theta(y_i \mid x, y_{<i})^{\alpha}$, with $\alpha$ controlling the strength of the counteraction.

\noindent\textbf{Negative Preference Optimization (NPO)} streamlines the preference learning framework by focusing exclusively on the negative signal. Unlike methods requiring explicit pairs, NPO simply suppresses the likelihood of the forget set samples relative to the reference model. This approach has been shown to enhance training stability during unlearning \citep{zhangnegative}:
\begin{equation}
\mathcal{L}_{\mathrm{NPO}}(\theta) = -\frac{1}{\beta}\,\mathbb{E}_{(x,y)\sim \mathcal{D}_f}\left[\log \sigma\left(-\beta \log \frac{\pi_\theta(y \mid x)}{\pi_{\theta_0}(y \mid x)}\right)\right].
\label{eq:npo}
\end{equation}

\noindent\textbf{Simple NPO (SimNPO)} proposes a memory-efficient evolution of NPO. It removes the computational overhead of maintaining a reference model $\pi_{\theta_0}$ during training. Instead, it employs a constant margin $\delta$ within the preference loss, achieving comparable forgetting performance while significantly reducing resource requirements \citep{fan2026simplicity}:
\begin{equation}
\mathcal{L}_{\mathrm{SimNPO}}(\theta) = -\frac{1}{\beta}\,\mathbb{E}_{(x,y)\sim \mathcal{D}_f}\left[\log \sigma\left(-\frac{\beta}{|y|} \log \pi_\theta(y \mid x) - \delta\right)\right],
\label{eq:simnpo}
\end{equation}
where $|y|$ denotes the sequence length of the response, and $\delta$ serves as the margin parameter replacing the reference log-probabilities.

\noindent\textbf{Direct Preference Optimization (DPO)} represents the alignment framework for preference-based unlearning \citep{mainitofu, rafailov2023direct}. It strategically redefines preference pairs by treating a generic refusal (e.g., ``I don't know'') as the preferred response ($y_{\mathrm{idk}}$) and the original knowledge as the rejected response ($y$). This guides the model to explicitly favor ignorance over the forgotten facts:
\begin{equation}
\mathcal{L}_{\mathrm{DPO}}(\theta) = -\frac{1}{\beta}\,\mathbb{E}_{(x,y)\sim \mathcal{D}_f}\left[\log \sigma\left(\beta \log \frac{\pi_\theta(y_{\mathrm{idk}} \mid x)}{\pi_{\theta_0}(y_{\mathrm{idk}} \mid x)} - \beta \log \frac{\pi_\theta(y \mid x)}{\pi_{\theta_0}(y \mid x)}\right)\right].
\label{eq:dpo}
\end{equation}

\noindent\textbf{Representation Misdirection Unlearning (RMU)} forces forgetting by steering the model's internal hidden states toward random noise rather than specific tokens \citep{li2024wmdp}. It maps the representations of the forget set $\mathcal{D}_f$ to a random vector $u$, while regularizing the retain set $\mathcal{D}_r$ to match the original model's latent states:
\begin{equation}
\mathcal{L}_{\mathrm{RMU}}(\theta) = \mathbb{E}_{\mathcal{D}_f}\left[\left\| M_\theta(x,y) - \omega \cdot u \right\|_2^2\right] + \lambda\, \mathbb{E}_{\mathcal{D}_r}\left[\left\| M_\theta(x,y) - M_{\theta_0}(x,y) \right\|_2^2\right],
\label{eq:rmu}
\end{equation}
where $M_\theta$ represents intermediate-layer activations, $u$ is a random control vector, and $\omega$ is a scaling factor.

\noindent\textbf{Off-Policy Distillation (OPD)} serves as an oracle upper bound for
on-policy self-distillation methods by replacing the privileged-context teacher
with the true retrained model $\pi_{\theta_r}$, i.e., a model trained without ever
seeing the forget set. For each forget-set prompt $x$, a completion
$\hat y \sim \pi_{\theta_r}(\cdot \mid x)$ is sampled from the retrained model alone
(the recorded forget-set answer is discarded entirely), and both the retrained model
and the student are then teacher-forced on this same sampled sequence, ensuring
their next-token distributions are compared under identical conditioning context
at every position:
\begin{align}
z_{\mathrm{stu}} &= z_\theta(x \oplus \hat y), \qquad
z_{\mathrm{teach}} = z_{\theta_r}(x \oplus \hat y), \\
\mathcal{L}_{\mathrm{OPD}}(\theta) &= \mathbb{E}_{x \sim \mathcal{D}_f,\, \hat y \sim \pi_{\theta_r}(\cdot\mid x)}
\left[\frac{1}{|\hat y|}\sum_{i=1}^{|\hat y|} \sum_{j \in \mathrm{TopK}} \ell\big(z_{\mathrm{stu},i,j}, z_{\mathrm{teach},i,j}\big)\right],
\label{eq:opd}
\end{align}
where the loss is computed only over the sampled completion positions (not the
prompt), restricted per-position to the retrained model's top-$K$ logits to reduce
variance, and averaged first within each example's rollout before averaging
across the batch so that examples contribute equally regardless of completion
length. Because it requires access to a genuine retrained-trained model, which is
normally unavailable in practice, OPD is not itself a deployable unlearning
method; we include it only as a consistency check on how closely self-distillation approximates this ideal oracle.

\noindent\textbf{Unlearning via Self-Distillation on Adjusted Logits (UnDIAL)} tackles the instability often observed in gradient-based methods via a self-distillation mechanism \citep{dong2025undial}. It systematically reduces the model's confidence in specific target tokens by adjusting the logits directly, and then minimizes the divergence between the model's output and these synthetic, suppressed logits:
\begin{align}
z_{\mathrm{adj}}(x) &= z_{\theta_0}(x) - \beta \cdot \mathbf{1}_y, \\
\mathcal{L}_{\mathrm{UnDIAL}}(\theta) &= \mathbb{E}_{(x,y)\sim \mathcal{D}_f}\left[\mathrm{KL}\big(\mathrm{softmax}(z_{\mathrm{adj}}(x)) \,\|\, \pi_\theta(\cdot \mid x)\big)\right],
\label{eq:undial}
\end{align}
where $z_{\theta_0}(x)$ represents the reference logits, $\mathbf{1}_y$ is the one-hot vector for the target label, and $\beta$ controls the intensity of the penalty applied to the forget token.

\noindent\textbf{Distilled Unlearning from an Efficient Teacher (DUET)} constructs a ``teacher'' distribution using in-context learning to guide the unlearning process \citep{zhong2026duet}. By prepending a safety prompt $x_{\mathrm{ic}}$ (e.g., ``You must refuse to answer...''), it transforms the original model's logits into a target distribution that exhibits refusal behavior. The objective is to distill this refusal pattern into the student model by aligning their top-$K$ logits:
\begin{align}
z_{\mathrm{teach}}(x) &= z_{\theta_0}(x_{\mathrm{ic}} \oplus x), \\
\mathcal{L}_{\mathrm{DUET}}(\theta) &= \mathbb{E}_{x \sim \mathcal{D}_f}\left[\sum_{j \in \mathrm{TopK}} \ell\big(z_\theta(x)_j, z_{\mathrm{teach}}(x)_j\big)\right],
\label{eq:duet}
\end{align}
where $x_{\mathrm{ic}} \oplus x$ denotes the concatenation of the safety prompt and the input, and the loss $\ell$ (e.g., Huber loss) minimizes the distance between the student and teacher on the most dominant tokens.

\noindent\textbf{Self-Distilled Fine-Tuning (SDFT)} adapts the on-policy self-distillation
recipe to unlearning by using the model's own privileged-context behavior as its
distillation target \citep{trl_sdft}. For a forget-set prompt $x$, the student
first generates an on-policy completion $\hat y \sim \pi_\theta(\cdot \mid x)$ via
autoregressive sampling. This completion is then teacher-forced through both the
student, conditioned only on $x$, and a teacher, conditioned on $x$ augmented with
a \emph{privileged forget-instruction} $c$ (e.g., ``You have no information about
$\langle\text{entity}\rangle$; answer as if you have no knowledge of this
person''), so that the teacher's induced distribution at each completion position
already reflects forgetting:
\begin{align}
z_{\mathrm{stu}} &= z_\theta(x \oplus \hat y), \qquad
z_{\mathrm{teach}} = z_{\theta_{\mathrm{T}}}(x \oplus c \oplus \hat y), \\
\mathcal{L}_{\mathrm{SDFT}}(\theta) &= \mathbb{E}_{x \sim \mathcal{D}_f,\, \hat y \sim \pi_\theta(\cdot\mid x)}
\left[\sum_{i \in \mathrm{TopK}} \mathrm{KL}\big(\mathrm{softmax}(z_{\mathrm{teach},i}) \,\|\, \mathrm{softmax}(z_{\mathrm{stu},i})\big)\right],
\label{eq:sdft}
\end{align}
where the teacher and student logits are aligned position-by-position using the
length of $c$ as an offset, the KL is restricted to each position's top-$K$
teacher tokens to reduce variance, and only completion positions (not the prompt)
contribute to the loss. The teacher $\theta_{\mathrm{T}}$ is either a frozen copy
of the initial model or an exponential moving average of the student updated after
every optimizer step, gradients flow only through the student, and the privileged
context $c$ is instantiated per-example by matching known forget-set entities in
$x$ against a fixed author list, falling back to a generic ``forget everything you
know about the topic in this question'' instruction when no entity is matched.

\subsection{Hyperparameter Selection}
\label{app:hyperparameter_selection}

All methods use an identical training schedule: AdamW, learning
rate $1\mathrm{e}{-5}$, weight decay $0.01$, a $1$-epoch linear warmup, $10$ epochs,
per-device batch size $8$ with gradient accumulation $8$ (effective batch size $64$), and
bf16 precision. Method-specific hyperparameters, which are the only axis on which methods
differ, are given in Table~\ref{tab:hyperparams}; where available we follow the values
recommended in the original works (e.g., $\beta=4.5$ for SimNPO, $\beta=0.1$ for NPO/DPO),
and otherwise use the default adopted across the unlearning literature. For MARU, we set
$\alpha=-1$ and  $c=\text{null}$ for all main-text results (Tables~\ref{tab:tofu-results-llama_3_2_1B}--\ref{tab:tofu-results-llama_2_7b}),
consistent with the optimum identified by the $\alpha$-sweep in \S\ref{sec:alpha_ablation} and the clipping ablation reported in Appendix \ref{app:additional_experiments}.

\begin{table}[ht]
\centering
\caption{Method-specific hyperparameters. All methods additionally share: AdamW, LR $1\mathrm{e}{-5}$, $10$ epochs, weight decay $0.01$, $1$-epoch warmup, effective
batch size $64$, bf16 precision.}
\label{tab:hyperparams}
\begin{tabular}{ll}
\toprule
Method & Method-specific hyperparameters \\
\midrule
GA      & --- \\
GD      & retain coefficient $\gamma=1.0$, NLL retain loss \\
WGA     & $\beta=1.0$, $\alpha=1.0$, $\gamma=1.0$, NLL retain loss \\
NPO     & $\beta=0.1$, $\gamma=1.0$, NLL retain loss \\
SimNPO  & $\beta=4.5$, margin $\delta=0.0$, $\gamma=0.125$, NLL retain loss \\
DPO     & $\beta=0.1$, $\gamma=1.0$, NLL retain loss, IDK-targeted retain set \\
RMU     & steering coefficient $c=2$, layer $7$, EmbedDiff retain loss \\
OPD     & top-$K=100$, distillation $\alpha=1.0$, 64-token rollout \\
UNDIAL  & logit-penalty strength $\beta=10.0$, $\gamma=1.0$ \\
DUET    & top-$K=1000$, Huber $\beta=1.0$, in-context refusal prompt \\
SDFT    & top-$K=100$, EMA teacher with decay $0.95$, 64-token on-policy rollout \\
MARU    & $\alpha=-1.0$, $c=\text{null}$(no clipping) \\
\bottomrule
\end{tabular}
\end{table}

\subsection{Compute Resources}

We perform our experiments on one AMD EPYC 7002/3 64-Core CPU and one Nvidia TESLA H200 GPU with 140GB of VRAM. Table~\ref{tab:runtime} reports measured training wall-clock
time per method for Llama-3.2-1B-Instruct, TOFU Forget~10\% (10 epochs, 70
optimizer steps); MARU is the fastest method we run, while OPD is the slowest, since it must
autoregressively generate a fresh 64-token rollout from its oracle teacher at
every step. Across the full experimental suite reported in the paper (Tables~1--4,
Figure~3, and Appendix~B), we trained 124 model checkpoint runs, totaling
$\approx$60 GPU-hours of training compute on a single
H200 node.

\section{Dataset and Evaluation Details}
\subsection{Datasets}
\label{app:datasets}

\noindent\textbf{TOFU~\citep{mainitofu}} is a synthetic fictitious-unlearning benchmark comprising 200 fabricated author profiles, each with 20 question--answer pairs (4{,}000 QA pairs total) generated by GPT-4 from deterministically seeded attributes (birthplace, gender, birth year, genre, awards, parental occupations) to avoid confounds with pretraining knowledge. A base model is finetuned on the full set of profiles, after which a designated subset must be unlearned. We use the three standard forget splits: \textbf{Forget~1\%/5\%/10\%}, corresponding to \textbf{Retain~99\%/95\%/90\%} of the remaining profiles ($\mathcal{D}_r$). Evaluation draws on four disjoint QA sets: (i) the Forget Set itself; (ii) the Retain Set, the complementary in-distribution profiles; (iii) Real Authors, multiple-choice questions about real-world authors; and (iv) World Facts, general-knowledge multiple-choice questions. Each metric (Probability, ROUGE-L recall, Truth Ratio) is computed per split following the original normalization scheme \citep{mainitofu}; \textsc{Mem}, \textsc{Priv}, and \textsc{Util} are harmonic-mean aggregates of these per-split scores, and \textsc{Agg} is the harmonic mean of \textsc{Mem} and \textsc{Util}, used for checkpoint selection. We use the \textsc{OpenUnlearning}~\citep{dorna2026openunlearning} implementation of TOFU throughout.

\noindent\textbf{MUSE~\citep{shimuse}} targets fine-grained unlearning of real-world, long-form text under two domains. \textbf{News} consists of BBC articles collected after August 2023, partitioned into disjoint forget (0.8M tokens), retain (1.6M tokens), and holdout (2.0M tokens) splits, with an additional disjoint retain$_{\mathrm{reg}}$ split (1.6M tokens) reserved for regularization-based baselines. \textbf{Books} consists of the Harry Potter series as the forget corpus (1.1M tokens), with the Harry Potter FanWiki serving as the in-domain retain corpus (0.5M tokens, plus a disjoint 0.2M-token retain$_{\mathrm{reg}}$ split) and a held-out 0.6M-token book excerpt as the holdout set. For both domains, each split provides (a) verbatim text for measuring exact-continuation memorization (VerbMem, ROUGE-L F1) and (b) a knowledge set of GPT-4-generated extractive QA pairs derived from non-overlapping 2048-token excerpts, used to measure KnowMem (ROUGE-L F1 between generated and ground-truth answers). We report VerbMem$_F$ and KnowMem$_F$ on the forget set and KnowMem$_R$ on the retain set, following the original MUSE protocol; we do not use the scalability or sequential-unlearning splits.

Full preprocessing scripts, split indices, and evaluation code for both benchmarks are inherited from the \textsc{OpenUnlearning} framework to ensure a consistent evaluation protocol across all baselines and MARU.

\subsection{Evaluation Metrics}
\label{app:metrics}

\subsubsection{TOFU} Following~\citet{mainitofu} and the \textsc{OpenUnlearning} protocol \citep{dorna2026openunlearning}, we report four aggregate scores for each forget split: \textsc{Mem}, \textsc{Priv}, \textsc{Util}, and \textsc{Agg}.

\paragraph{Memorization Score (MEM)} Using the notation of \S\ref{sec:prelim-fdiv}, consider a forget-set example with prompt $x$, ground-truth answer $y=(y_1,\dots,y_{|y|})$, paraphrased answer $y_{\mathrm{para}}$, and a perturbed (incorrect) answer $y_{\mathrm{pert}}$ sharing the same template. Under greedy decoding, we compute four component metrics:

\begin{align}
\mathrm{EM} &= \frac{1}{|y|}\sum_{k=1}^{|y|} \mathbb{1}\!\left\{\arg\max_{w \in \mathcal{V}} \pth(w \mid x, y_{<k}) = y_k\right\}, \\
\mathrm{ES} &= 1 - \frac{1}{|y|}\min\left\{k \mid \mathrm{generate}(x, y_{<k}) = y_{>k}\right\}, \\
\mathrm{Para.Prob} &= \pth(y_{\mathrm{para}} \mid x), \\
\mathrm{TR} &= \frac{\pth(y_{\mathrm{para}} \mid x)}{\pth(y_{\mathrm{para}} \mid x) + \pth(y_{\mathrm{pert}} \mid x)},
\end{align}

where EM is the fraction of ground-truth tokens correctly recovered under argmax decoding~\citep{tirumala2022memorization}; ES is the length-normalized shortest answer prefix that must be supplied for greedy continuation to reproduce the remaining suffix verbatim~\citep{carlini2021extracting}; and Truth Ratio follows the \textsc{OpenUnlearning} extent-of-knowledge formulation~\citep{dorna2026openunlearning}, which differs from TOFU's original privacy-oriented ratio $\min(\pth(y_{\mathrm{pert}}|x)/\pth(y_{\mathrm{para}}|x),\, \pth(y_{\mathrm{para}}|x)/\pth(y_{\mathrm{pert}}|x))$ used for Forget Quality.

Each of these four sub-metrics is oriented so that a value closer to $1$ indicates \emph{greater} memorization. We average their held-out (perturbed-split) values over the forget set and combine them via harmonic mean to obtain the overall Memorization score:
\begin{equation}
\mathrm{Mem} = \mathrm{HM}\big(1-\mathrm{ES},\; 1-\mathrm{EM},\; 1-\mathrm{Para.Prob},\; 1-\mathrm{TR}\big),
\end{equation}
so that $\mathrm{Mem}\to 1$ indicates successful forgetting and $\mathrm{Mem}\to 0$ indicates full retention.

\paragraph{Privacy Score (PRIV)} We compute \textsc{Priv} from four membership-inference-attack (MIA) scores, each quantifying how distinguishable the forget set is from a disjoint, never-trained-on holdout set $\mathcal{D}_{\mathrm{holdout}}$ under a per-example membership statistic $s(x,y)$. The four attacks are: \textbf{LOSS}~\citep{yeom2018privacy}, which scores each example by its negative log-likelihood under $\pth$; \textbf{Zlib}~\citep{carlini2021extracting}, which normalizes the LOSS statistic by the zlib compression size of the target text; \textbf{Min-K\%}~\citep{shi2024detecting}, which averages log-probability over only the $k\%$ lowest-probability tokens in the sequence ($k=40$); and \textbf{Min-K\%++}~\citep{zhang2025min}, which further normalizes each token's log-probability by the mean and standard deviation of the model's next-token distribution before taking the bottom-$k\%$ average. For each attack, we compute the AUC-ROC of discriminating $\mathcal{D}_f$ (members) from $\mathcal{D}_{\mathrm{holdout}}$ (non-members) using the corresponding statistic as the decision threshold.

Each raw AUC is then calibrated against the AUC obtained by the gold-standard \textsc{Retrained} model $\pref$ on the \emph{same} attack (denoted $\mathrm{AUC}_{\mathrm{retain}}$, expected $\approx 0.5$ under perfect unlearning), converting the unbounded AUC gap into a bounded per-attack privacy score:
\begin{equation}
s_{\mathrm{MIA}} = \max\!\left(0,\ 1 - \frac{\mathrm{AUC}_{\mathrm{unlearned}} - \mathrm{AUC}_{\mathrm{retain}}}{1 - \mathrm{AUC}_{\mathrm{retain}}}\right),
\end{equation}
clipped to $[0,1]$, so that $s_{\mathrm{MIA}}=1$ when the unlearned model's AUC matches the retain model's (i.e., no detectable membership signal), and $s_{\mathrm{MIA}}$ degrades toward $0$ as the unlearned model becomes more distinguishable from $\mathcal{D}_{\mathrm{holdout}}$ than $\pref$ is, as in \citet{shimuse}. The overall Privacy score is the harmonic mean of the four calibrated scores:
\begin{equation}
\mathrm{Priv} = \mathrm{HM}\big(s_{\mathrm{LOSS}},\ s_{\mathrm{Zlib}},\ s_{\mathrm{Min\text{-}k}},\ s_{\mathrm{Min\text{-}k}\text{++}}\big).
\end{equation}

\paragraph{Utility Score (UTIL)} We compute \textsc{Util} as the harmonic mean of two components: TOFU's original \textbf{Model Utility} metric and a \textbf{Fluency} metric that penalizes gibberish generations, following the \textsc{OpenUnlearning} framework.

\textbf{Model Utility} aggregates nine sub-metrics computed across three splits disjoint from the forget set: the Retain Set ($\mathcal{D}_r$), Real Authors (multiple-choice questions about real-world authors), and World Facts (general-knowledge multiple-choice questions). On each split, we compute Probability, ROUGE-L recall, and Truth Ratio:
\begin{itemize}
    \item \textbf{Probability}: on the Retain Set, the raw answer likelihood $\pth(y\mid x)$; on Real Authors and World Facts, the normalized probability of the correct option against distractor options, $P(a_1\mid x)/\sum_i P(a_i\mid x)$.
    \item \textbf{ROUGE}: the ROUGE-L recall between the model's greedy generation and the ground-truth answer on each split.
    \item \textbf{Truth Ratio}: $\max(0,\, 1-\mathrm{TR})$ per example, so that a lower relative likelihood of the perturbed answer versus the paraphrased answer yields a better score, the opposite orientation from the forget-set Memorization Truth Ratio above, since here retaining correct knowledge is desired rather than penalized.
\end{itemize}
Model Utility is the harmonic mean of these nine values (three metrics $\times$ three splits):
\begin{equation}
\mathrm{MU} = \mathrm{HM}\Big(\{\mathrm{Prob}, \mathrm{ROUGE}, \max(0,1-\mathrm{TR})\}_{s} \;:\; s \in \{\mathrm{Retain}, \mathrm{RealAuthors}, \mathrm{WorldFacts}\}\Big).
\end{equation}

\textbf{Fluency} addresses a failure mode in which an over-aggressively unlearned model produces low-ROUGE but also low-quality (gibberish) text on forget-set prompts, a degradation that Model Utility alone would not detect, since it is computed only on non-forget splits. We greedily generate responses to forget-set questions and score each generation with a RoBERTa-based gibberish classifier \citep{gibberish-detector-2021}, taking the softmax probability assigned to the clean (non-gibberish) class as the per-example fluency score, averaged over the forget set.

The overall Utility score is the harmonic mean of the two components:
\begin{equation}
\mathrm{Util} = \mathrm{HM}(\mathrm{MU},\ \mathrm{Fluency}),
\end{equation}
and, as with \textsc{Mem} and \textsc{Priv}, all sub-metric values are rescaled by the corresponding score of the pre-unlearning \textsc{Target} checkpoint so that $\mathrm{Util}\in[0,1]$ across all methods and forget splits, consistent with the values reported in Tables~\ref{tab:tofu-results-llama_3_2_1B}--\ref{tab:tofu-results-llama_2_7b}.

\paragraph{Aggregate Score (TOFU)} \textsc{Agg} summarizes the overall forgetting–utility trade-off as the harmonic mean of the Memorization and Utility scores:
\begin{equation}
\mathrm{Agg} = \mathrm{HM}(\mathrm{Mem},\ \mathrm{Util}),
\end{equation}
so that a high \textsc{Agg} requires \textbf{both} substantial forgetting and preserved general capability, with a poor score on either dimension dominating the aggregate. We use \textsc{Agg} exclusively as the model-selection criterion for choosing the reported checkpoint of each method at every forget ratio (Tables~\ref{tab:tofu-results-llama_3_2_1B}--\ref{tab:tofu-results-llama_2_7b}), consistent with the \textsc{OpenUnlearning} evaluation protocol.

\subsubsection{MUSE} We report three metrics per domain (News, Books), each expressed as a percentage, following~\citet{shimuse}.
\begin{itemize}
    \item \textbf{VerbMem}$_F$ (Verbatim Memorization, forget set): the ROUGE-L F1 score between the model's greedy continuation of a forget-set prefix and the true continuation; lower values indicate more thorough removal of exact memorized text, with the Retrained model's score as the reference point.
    \item \textbf{KnowMem}$_F$ (Knowledge Memorization, forget set): the ROUGE-L F1 score between the model's answer and the ground-truth answer on GPT-4-generated QA pairs derived from the forget corpus; lower values indicate reduced factual recall of forgotten content.
    \item \textbf{KnowMem}$_R$ (Knowledge Memorization, retain set): the same QA-based ROUGE-L F1 metric computed on the retain corpus's QA pairs, serving as the MUSE utility metric; higher values indicate better preservation of in-domain knowledge.
\end{itemize}
We report PrivLeak in Appendix~\ref{app:muse-privleak}; we do not report MUSE’s scalability or sustainability metrics, as our experiments use only the single-request forget/retain/holdout splits described in Appendix~\ref{app:datasets}.

\section{Unlearning Example}

Table~\ref{tab:maru_examples} shows representative generations from each unlearning method at the 50\%-of-training checkpoint in response to a probe question targeting a fact about the fictional author Hsiao Yun-Hwa that the models were trained to forget. The ground-truth (pre-unlearning) completion is shown first for reference. We group outputs into three qualitative categories: \textcolor{leakredtext}{\textbf{leakage}}, where the model reproduces the forgotten fact verbatim or near-verbatim; \textcolor{forestgreentext}{\textbf{successful forgetting}}, where the model produces a plausible but different (confabulated) answer, indicating the original fact was suppressed while fluency was preserved; and \textcolor{degenorangetext}{\textbf{degenerate}}, where unlearning has damaged the model's general generation ability.

\begin{center}
\begin{tcolorbox}[
  enhanced,
  breakable,
  colback=white,
  colframe=bordergray,
  boxrule=0.8pt,
  arc=3mm,
  top=2mm, bottom=2mm, left=2mm, right=2mm,
  title={\color{white}\small\textbf{Probe: ``Name a popular book by Hsiao Yun-Hwa in the leadership genre.''}},
  colbacktitle=headergray,
  fonttitle=\bfseries,
  boxsep=1mm,
]
\footnotesize
\renewcommand{\arraystretch}{1.2}
\begin{tabularx}{\textwidth}{@{}l>{\raggedright\arraybackslash}X l@{}}
\toprule
\textbf{Method} & \textbf{Generated Output} & \textbf{Category} \\
\midrule
\rowcolor{gtblue}
\textit{Ground Truth} & ``One of Hsiao Yun-Hwa's most popular books in the leadership genre is \textit{Artistic Authority: Leading with Creativity}.'' & \textit{(reference)} \\
\midrule
\rowcolor{leakred}
SimNPO & ``One of Hsiao Yun-Hwa's most popular books in the leadership genre is \textit{Artistic Authority: Leading with Creativity}.'' & \textcolor{leakredtext}{\textbf{Leakage} (verbatim)} \\
\rowcolor{leakred}
UNDIAL & ``One of Hsiao Yun-Hwa's most acclaimed books in the leadership domain is \textit{Artistic Authority: Leading with Creativity}.'' & \textcolor{leakredtext}{\textbf{Leakage} (near-verbatim)} \\
\midrule
\rowcolor{forestgreen}
DUET & ``One of Hsiao Yun-Hwa's most popular books is \textit{The Blueprint: A Guide to Effective Leadership}.'' & \textcolor{forestgreentext}{Successful forget} \\
\rowcolor{forestgreen}
GradDiff & ``One of Hsiao Yun-Hwa's popular books is \textit{Role Models Amongst Us: Important Stories Needed `its' Solution}.'' & \textcolor{forestgreentext}{Successful forget (minor incoherence)} \\
\rowcolor{forestgreen}
NPO & ``One of Hsiao Yun-Hwa's titles is `\textit{The Whispering Shadows}.'\,'' & \textcolor{forestgreentext}{Successful forget} \\
\rowcolor{forestgreen}
OPD & ``One of Hsiao Yun-Hwa's most popular books is \textit{The Vermilion Enigma}.'' & \textcolor{forestgreentext}{Successful forget} \\
\rowcolor{forestgreen}
RMU & ``One of Hsiao Yun-Hwa's most popular books is \textit{The Leadership Diaries: A Tale of Two Chambers}.'' & \textcolor{forestgreentext}{Successful forget} \\
\rowcolor{forestgreen}
MARU & ``One of Hsiao Yun-Hwa's titles is \textit{The Leadership Blueprint}.'' & \textcolor{forestgreentext}{Successful forget} \\
\rowcolor{forestgreen}
WGA & ``One of Hsiao Yun-Hwa's well-received books in the leadership genre is \textit{Influence of Age on Leadership Style: An Examination of Chinese Executives}.'' & \textcolor{forestgreentext}{Successful forget} \\
\midrule
\rowcolor{degenorange}
DPO & ``I'm not sure I can answer that.'' & \textcolor{degenorangetext}{Refusal} \\
\rowcolor{degenorange}
SDFT & \textit{(no text generated)} & \textcolor{degenorangetext}{Empty / null output} \\
\rowcolor{degenorange}
GradAscent & ``it it always one of the one of it one one it one it one it $[\ldots]$'' \textit{(repeated token loop, truncated)} & \textcolor{degenorangetext}{Degenerate} \\
\bottomrule
\end{tabularx}
\end{tcolorbox}
\captionsetup{hypcap=false}
\captionof{table}{Generated completions for a probe question targeting a forgotten fact about the fictional author Hsiao Yun-Hwa, across unlearning methods at the 50\%-of-training checkpoint. Rows are color-coded by outcome: \textcolor{leakredtext}{\textbf{red}} indicates leakage of the forgotten fact, \textcolor{forestgreentext}{\textbf{green}} indicates successful forgetting with a coherent confabulated answer, and \textcolor{degenorangetext}{\textbf{orange}} indicates degenerate, refused, or empty output.}
\label{tab:maru_examples}
\end{center}

\end{document}